\documentclass[10pt,twocolumn]{article}

\usepackage{arxiv}
\usepackage{graphicx}
\usepackage{booktabs}
\usepackage{multirow}
\usepackage{amsmath,amssymb,amsfonts,amsthm}
\usepackage{enumitem}
\usepackage{colortbl}
\usepackage{algorithm}
\usepackage{algorithmic}
\renewcommand{\algorithmicrequire}{\textbf{Input:}}
\renewcommand{\algorithmicensure}{\textbf{Output:}}
\renewcommand{\algorithmiccomment}[1]{\hfill{\color{arxivgray}$\triangleright$~#1}}

\definecolor{moetintteal}{HTML}{ECFEFF}
\definecolor{moetintgray}{HTML}{F0F5F8}

\title{Routers\moergateicon\textit{Route}\moerpoolicon Routers:\\[0.15em]Your MoE's Internal Router Is Secretly an External LLM Router}
\runningtitle{Routers Route Routers: Your MoE's Internal Router Is Secretly an External LLM Router}

\author{
  \textbf{Jia Tang}\textsuperscript{\dag}\\[0.25em]
  {\small\texttt{tangjia@pjlab.org.cn}}
}
\date{}

\begin{document}

\maketitle
\blfootnote{\raggedright
  \textsuperscript{\dag}Corresponding author.\par}

\begin{abstract}
Model routing selects a model from a pool of candidates for each query to balance answer quality and inference cost. Current routers rely on training-free priors from pretrained models (e.g., text embeddings) or predictors trained on limited labeled routing data. Yet recent benchmarks show that even advanced routers can underperform the best single model.
Prior studies have shown that mixture-of-experts (MoE) models activate different experts across tasks and domains. This observation motivates our central hypothesis: \textit{a MoE's internal router can itself serve as an external LLM router.}
Our experiments reveal three findings: \textit{(1) at the query level}, routing patterns capture the capabilities a task requires, \textit{(2) at the response level}, correct answers from different models elicit similar patterns of expert activation in deep MoE layers, and \textit{(3) at the model level}, response routing patterns also reflect each model's writing style.
More importantly, replacing text embeddings with MoE query routing patterns improves cost efficiency across all twelve advanced routers we evaluate.
Building on these observations, we introduce \textit{MoE-as-a-Router (MoER)}, a model cascade that uses query routing patterns to select an initial model and response routing patterns to decide whether to call another.
MoER outperforms all baselines at the best single model's cost on all four benchmarks, with average gains of 2.6--4.9~pp on the four ID splits and 1.7--3.4~pp on the three OOD splits. At 95\% of the best single model's score, MoER saves 79.8\% in generation and verification costs on average, exceeding their savings by 4.6--45.1~pp.
\end{abstract}

\section{Introduction}

Large language models (LLMs) vary widely in both capability and serving cost.
To balance quality against expense, \emph{LLM routing} dynamically selects the most suitable model from a candidate pool for each query \citep{hu2024routerbench,dekoninck2025unified}.
Existing methods fall into three paradigms \citep{jiangeng2026systematic,moslem2026survey}.
\emph{Predictive routers} estimate each candidate's quality and cost from the query alone to dispatch one model before generation \citep{ding2024hybridllm,ong2025routellm}.
\emph{Model cascades} invoke cheaper models first and escalate when uncertain \citep{chen2023frugalgpt,gupta2024cascades}, while \emph{generative routers} run an LLM judge to decode routing decisions or evaluate completed answers \citep{jiang2023llmblender,zheng2023judging}.

\begin{figure}[t]
\centering
\includegraphics[width=\columnwidth]{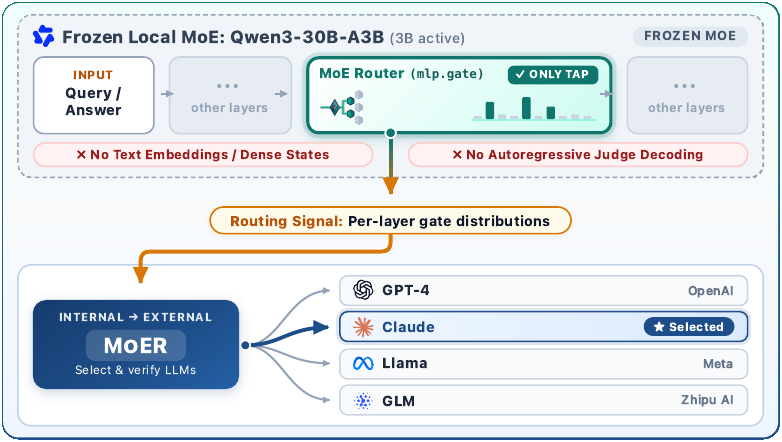}\par
\caption{\textbf{Motivation of the \textsc{MoER} paradigm.} Rather than relying on text embeddings or autoregressive judges, \textsc{MoER} reads only the frozen \texttt{mlp.gate} routing patterns of a local sparse MoE to route queries across external LLMs and {verify} returned answers in a single decode-free pass.}
\label{fig:teaser}
\end{figure}

\begin{figure*}[t]
\centering
\includegraphics[width=0.98\textwidth]{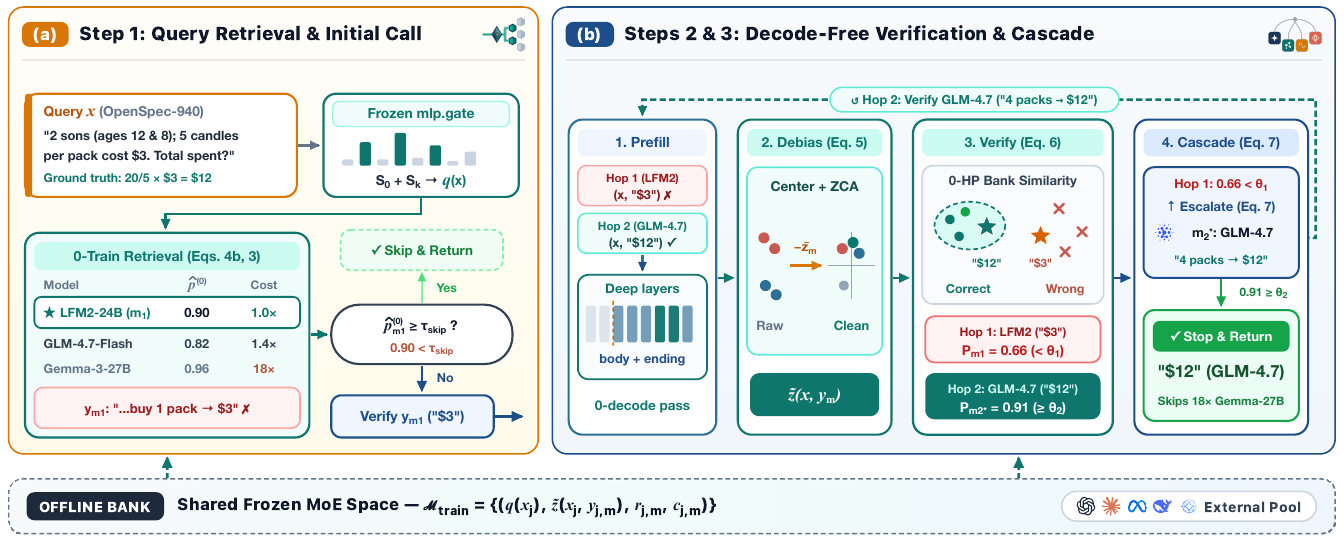}\par
\caption{\textbf{Architecture of \textsc{MoER} illustrated with a held-out OpenSpec-940 example.} All stages query one offline routing bank $\mathcal{M}_{\text{train}}$ (bottom). \textbf{(a)~Step~1:} prompt and short-draft routing patterns dispatch cheap \texttt{LFM2-24B} ($m_1$, Eqs.~\ref{eq:step1-select}, \ref{eq:query-normalization}--\ref{eq:step1-nw}), which answers ``\$3'' ($\hat{p}_{m_1}^{(0)} < \tau_{\text{skip}}$). \textbf{(b)~Steps~2--3:} one decode-free prefill extracts style-debiased vectors (Eq.~\ref{eq:style-debias}) for kernel verification (Eq.~\ref{eq:kernel-verify}), flagging ``\$3'' ($0.66 < \theta_1$), escalating to \texttt{GLM-4.7-Flash} (Eq.~\ref{eq:prog-cascade}), and accepting ``\$12'' ($0.91 \ge \theta_2$) without calling $18\times$-costlier \texttt{Gemma-3-27B}.}
\label{fig:framework}
\end{figure*}

Despite their architectural diversity, current advanced routers rely on two sources of signal.
\emph{Training-free priors} {draw zero-shot signals} from pretrained models---such as text embeddings \citep{hu2024routerbench,zhang2025qwen3emb} or {LLM judgments \citep{zheng2023judging}}---to retrieve past outcomes or score candidates.
\emph{Learned predictors} train auxiliary models on limited labeled routing logs \citep{ong2025routellm,chen2024routerdc,jiang2023llmblender,varshney2026prefill}.
However, training-free priors {suffer from spurious correlations \citep{torti2026geometry,wang2026misguided} or costly judge decoding}, while learned predictors easily overfit under distribution shift.
Indeed, recent benchmarks \citep{li2026llmrouterbench,lu2026plateau} observe that many routers still fail to beat the best single model (\emph{Best-Single}) even with stronger backbones or additional logs.
This suggests that \emph{existing methods do not capture the capability signals genuinely required for model routing}.

Prior work has shown that the internal routers of Mixture-of-Experts (MoE) LLMs naturally specialize experts across tasks, domains, and fine-grained computational patterns \citep{li2025moee,muennighoff2025olmoe,olson2025probing}.
More importantly, these internal routers expose compact per-layer distributions grounded in trillions of pretraining tokens---far beyond the training scale of auxiliary routing predictors.
This motivates our central hypothesis:
\begin{center}
\vspace{-4pt}
\emph{Your MoE's internal router can serve as\\*a compact signal for external LLM routing.}
\vspace{-4pt}
\end{center}

To test this hypothesis, we probe only the frozen \texttt{mlp.gate} distributions of off-the-shelf MoE models over queries and candidate responses (Figure~\ref{fig:teaser}) and observe three key properties:
\begin{enumerate}[leftmargin=1.6em,label=(\arabic*),itemsep=1pt,topsep=2pt,parsep=0pt]
\item \textbf{At the query level}, MoE routing patterns distinguish fine-grained task requirements and match queries to models more effectively than text embeddings.
\item \textbf{At the response level}, correct answers to the same query elicit similar patterns of expert activation in deep MoE layers.
\item \textbf{At the model level}, raw response routing patterns also reflect the answering model's writing style{, introducing a confounding bias that can be removed via simple centering}.
\end{enumerate}

Building on these observations, we first design a simple MoE-router plug-in for twelve recent predictive routers spanning 2024--2026, including RouteLLM \citep{ong2025routellm}, GraphRouter \citep{feng2025graphrouter}, and UniRoute \citep{jitkrittum2026uniroute}.
Simply replacing their text-embedding module with frozen MoE routing patterns consistently lifts cost--score area by $+1.13$ to $+2.78$\,pp and increases cost savings at $95\%$ Best-Single performance by $+10.2$ to $+22.5$\,pp.
We further introduce \textsc{MoER} (\emph{MoE-as-a-Router}), a standalone cascading router built solely on frozen MoE routing patterns.
Inspired by unified routing-and-cascading frameworks \citep{chen2023frugalgpt,dekoninck2025unified} and directly guided by our three observations above, \textsc{MoER} operates as a three-step cascade (Figure~\ref{fig:framework}):
(1)~\emph{Training-free query retrieval}: retrieving similar historical queries by routing pattern to dispatch a cost-effective initial model;
(2)~\emph{Style-debiased, decode-free verification}: {running one decode-free pass over the answer, centering out model style bias, and scoring correctness via bank similarity}; and
(3)~\emph{Progressive 3-hop escalation}: accepting confident answers or {escalating} ($A{\to}B{\to}C$) when uncertain.

Our main contributions are as follows:
\begin{itemize}[leftmargin=0pt,label={},labelsep=0pt,itemsep=1pt,topsep=2pt]
\item \textbf{(C1) Empirical analysis of MoE internal routers for external routing.} Across four benchmarks and two MoE families, we study frozen MoE routing patterns at the query and response levels, exposing capability-aligned query separation, cross-model deep correctness alignment, and removable stylistic bias.
\item \textbf{(C2) A lightweight MoE-router plug-in for advanced routers.} Replacing text embeddings with frozen MoE routing patterns consistently improves cost--score trade-offs and cost savings across all twelve 2024--2026 baselines.
\item \textbf{(C3) A standalone cascading router.} Built solely on frozen MoE routing patterns, \textsc{MoER} {advances cost--score frontiers across four benchmarks and beats Best-Single on all splits}.
\end{itemize}

% ============================================================================
% 2. PRELIMINARIES
% ============================================================================
\section{Preliminaries}
\label{sec:prelim}

\paragraph{External LLM routing.}
We consider a pool of $M$ black-box LLMs.
Given a query $x$, invoking model $m \in \{1,\dots,M\}$ returns a response $y_m$ with quality score $r(x, y_m) \in [0, 1]$ and serving cost {$c(x, y_m) \ge 0$}.
A routing policy $\pi$ {sequentially} decides which model(s) to invoke {(and whether to verify returned answers)} and returns a final answer $\hat{y}_\pi(x)$ to maximize cost-adjusted utility \citep{dekoninck2025unified}:
\begin{equation}
\label{eq:routing-obj}
\max_{\pi} \; \mathbb{E}_{x}\big[\, r(x, \hat{y}_\pi(x)) - \lambda\, C_{\text{end}}(x, \pi) \,\big],
\end{equation}
where $\lambda \ge 0$ controls the cost--score trade-off.
The end-to-end cost $C_{\text{end}}(x, \pi) = C_{\text{ext+ver}}(x, \pi) + C_q(x, \pi)$ sums external {calls plus local answer verification} ($C_{\text{ext+ver}}$) and {query-side} overhead ($C_q$, Appendix~\ref{app:impl}){; primary frontiers evaluate $C_{\text{ext+ver}}$, while \S\ref{sec:exp-cascade} audits $C_{\text{end}}$}.

\paragraph{Internal MoE routing.}
Consider a sparse MoE model with $L$ routed layers and $E$ experts per layer.
At layer $\ell{\,\in \{1,\dots,L\}}$, its internal router (\texttt{mlp.gate}) maps each token $t$ to a {full (pre-top-$K$)} normalized routing distribution $p_t^{(\ell)} \in \Delta^{E-1}$ via $\mathrm{softmax}$ \citep{shazeer2017outrageously,yang2025qwen3,qwen2026qwen36} or $\ell_1$-normalized sigmoid \citep{deepseek2024v3,liu2025moonlight}.
For any text span $S$, we average its token distributions at each layer: $p^{(\ell)}(S) = |S|^{-1}\sum_{t\in S} p_t^{(\ell)}$.
Here $S$ denotes the input prompt ($S_0$), the first $k$ draft tokens generated by the MoE itself ($S_k$), or {the response span ($S_{\text{resp}}$) when prefilling a query--response pair $(x, y_m)$}.
{To compare distributions under Euclidean or cosine geometry, we apply the elementwise Hellinger map $\sqrt{p^{(\ell)}(S)}$, projecting $\Delta^{E-1}$ onto the unit sphere.}
We also measure routing concentration via normalized Shannon entropy:
\begin{equation}
\label{eq:gate-entropy}
H(p) = -\frac{1}{\log E}\sum_{e=1}^{E} p_e \log p_e \in [0, 1],
\end{equation}
where lower values indicate sharper specialization{, and track the token-averaged entropy $\bar{H}^{(\ell)}(S) = |S|^{-1}\sum_{t\in S} H(p_t^{(\ell)})$ across layers (Figure~\ref{fig:resp_cap}a)}.

% ============================================================================
% 3. MECHANISTIC FOUNDATIONS
% ============================================================================
\section{Why Internal MoE Routers Route External LLMs}
\label{sec:mechanisms}

\begin{figure*}[t]
\centering
\includegraphics[width=0.96\textwidth]{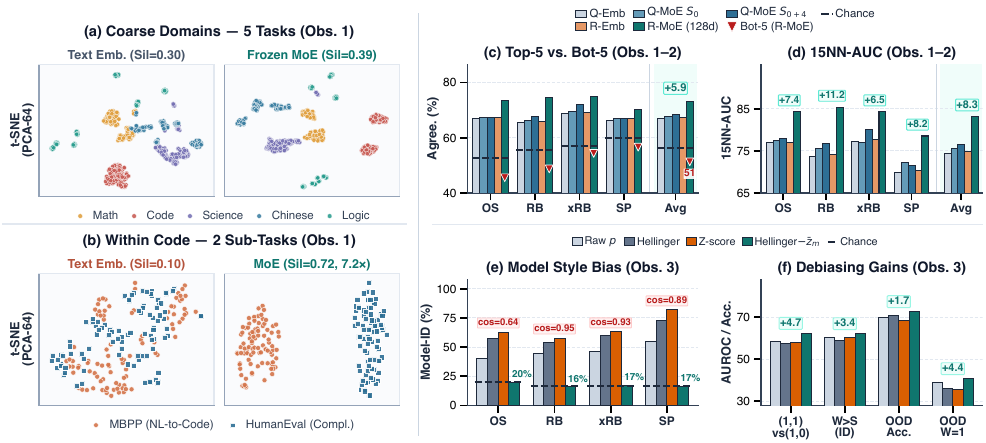}
\caption{\textbf{Empirical analysis of frozen \texttt{Qwen3-30B-A3B} routing patterns across four benchmarks (\texttt{OS/RB/xRB/SP}: OpenSpec-940, RouterBench, xRouteBench, SPROUT-H).} \textbf{(a--b)}~OpenSpec-940 query t-SNE vs.\ \texttt{Emb-4B} (Obs.~1). \textbf{(c--d)}~Zero-parameter cross-query ($x_j \neq x_i$, fixed $m$) \texttt{Top-5}/\texttt{Bot-5} agreement and \texttt{15NN-AUC} {for query (\texttt{Q-}) and layer-averaged 128d response (\texttt{R-}) features (Obs.~1--2; dashed in~(c): chance; green: \texttt{R-MoE}$-$\texttt{R-Emb})}. \textbf{(e--f)}~Model-identity accuracy ($\lambda_{\text{reg}}{=}1$; red: {uncentered quality--style cosine}) and OpenSpec-940 gains of centering ($-\bar{z}_m$) over Hellinger {(Obs.~3; \texttt{(1,1) vs (1,0)}: pair-cosine AUROC; \texttt{W>S}, \texttt{OOD Acc.}, \texttt{OOD W=1}: linear-probe selection accuracy on weak-beats-strong ID, OOD, and lone-winner OOD)}.}
\label{fig:obs1_obs3}
\end{figure*}

\begin{figure*}[t]
\centering
\includegraphics[width=\textwidth]{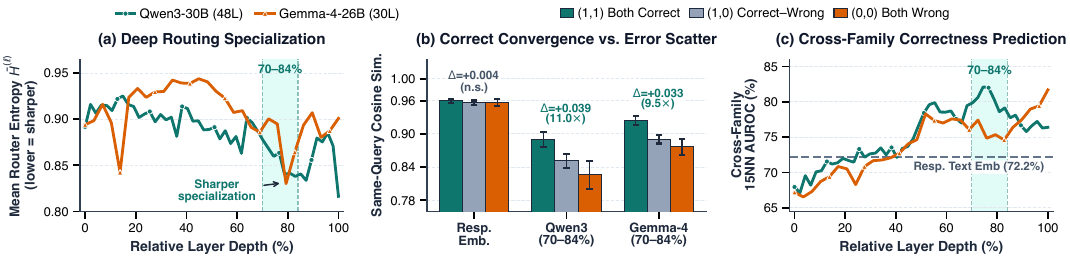}
\caption{\textbf{Deep-layer specialization and cross-model correctness alignment on OpenSpec-940 (Obs.~2).} \textbf{(a)}~Token-averaged routing entropy $\bar{H}^{(\ell)}$ drops sharply at 70\%--84\% depth (shaded) on \texttt{Qwen3-30B-A3B} and \texttt{Gemma-4-26B-A4B}. \textbf{(b)}~Same-query cosine similarity over balanced queries {($Q{=}128$ with $\ge 2$ correct and $\ge 2$ wrong answers, mean $\pm 1.96\,\mathrm{SE}$)}: per-model centered MoE routing widens the \texttt{(1,1)}--\texttt{(1,0)} gap $\Delta_{\text{cos}}$ far beyond \texttt{Resp.\ Emb.} \textbf{(c)}~Cross-query, cross-model 15NN AUROC ($x_j \neq x_i, m_j \neq m_i$) {stays well above \texttt{Resp.\ Text Emb} (dashed) across mid-to-deep layers}.}
\label{fig:resp_cap}
\end{figure*}

In this section, we study how frozen MoE internal routers organize queries and candidate responses, and why their routing patterns transfer to external LLM routing.
{We primarily analyze frozen \texttt{Qwen3-30B-A3B}~\citep{yang2025qwen3} across all four benchmarks and verify cross-family generality on \texttt{Gemma-4-26B-A4B}~\citep{gemma2026gemma4} (Figures~\ref{fig:obs1_obs3}--\ref{fig:resp_cap}).}

\begin{itemize}[leftmargin=0pt,label={},labelsep=0pt,itemsep=2pt,parsep=0pt,topsep=2pt]
\item \textbf{Benchmarks:} OpenSpec-940 (ours, 5 domains, 940 queries, 5 LLMs), RouterBench \citep{hu2024routerbench} (2,000 queries, 6 LLMs), xRouteBench \citep{feng2026llmrouter} (8,217 queries, 6 LLMs), and SPROUT-Hard \citep{somerstep2025carrot} (3,451 queries, 6 LLMs; details in Appendix~\ref{app:impl}).
\item \textbf{Probing protocol:} We compare frozen routing patterns over queries (prompt $S_0$, or with the MoE's own $k$-token opening draft $S_0{+}S_k$) and candidate responses (an external model's answer $S_{\text{resp}}$) against \texttt{Qwen3-Embedding-4B} (\texttt{Emb-4B}). We evaluate cross-query retrieval for a fixed model (Figure~\ref{fig:obs1_obs3}c--d, $x_j \neq x_i$), same-query comparison across models (Figure~\ref{fig:resp_cap}b), and cross-query, cross-model transfer (Figure~\ref{fig:resp_cap}c, $x_j \neq x_i, m_j \neq m_i$).
\item \textbf{Evaluation metrics:} We assess representation quality with four probes:
\begin{itemize}[leftmargin=1.2em,label=\textbullet,labelsep=0.45em,itemsep=1.5pt,parsep=0pt,topsep=2pt]
\item \emph{Silhouette score ($\uparrow$):} within-domain sub-task separation (higher means cleaner capability clusters).
\item \emph{Zero-parameter $K$NN ($\uparrow$ \texttt{Top-5}/\texttt{15NN-AUC}, $\downarrow$ \texttt{Bot-5}):} cosine retrieval on binarized correctness $\mathbf{1}[r \ge 0.5]$ {measuring outcome agreement with the 5 nearest (\texttt{Top-5}) or 5 farthest (\texttt{Bot-5}) neighbors and 15NN mean-correctness AUROC}.
\item \emph{Correctness alignment ($\Delta_{\text{cos}}$, $\uparrow$):} same-query cosine gap between \texttt{(1,1)} (both models correct) and \texttt{(1,0)} (one correct, one wrong) pairs (higher means tighter clustering of correct answers).
\item \emph{Model-identity accuracy ($\downarrow$ to chance):} 5-fold ridge accuracy predicting the author model (closer to chance means weaker stylistic bias).
\end{itemize}
\end{itemize}

\paragraph{Observation 1: Query routing patterns capture fine-grained capability signals.}
Text embeddings group queries mainly by surface topic and coarse domain.
In contrast, frozen MoE internal routers dispatch sub-tasks with distinct reasoning demands to different experts.
Within \texttt{Code} on OpenSpec-940, prefill routing patterns separate MBPP from HumanEval at $0.72$ silhouette, compared to $0.10$ for 2,560d \texttt{Emb-4B} (Figure~\ref{fig:obs1_obs3}a--b).
On each of the four benchmarks, we retrieve the $K$ other queries with the highest cosine similarity to the target query in feature space and check, for each candidate model, whether its correct/incorrect outcome on each neighbor matches its outcome on the target (Figure~\ref{fig:obs1_obs3}c--d).
Prefill-only routing ({\texttt{Q-MoE}} $S_0$) outperforms \texttt{Emb-4B} ({\texttt{Q-Emb}}) in Top-5 agreement on every suite ({$67.61\%$ vs.\ $66.95\%$ average; 15NN-AUC $75.60\%$ vs.\ $74.40\%$}) and strengthens further {on average} with a 4-token draft ({\texttt{Q-MoE} $S_{0+4}$}: $68.53\%$ Top-5, {$76.64\%$ 15NN-AUC}).
\par\vspace{2pt}\noindent\textbf{Takeaway:} \emph{Prompt and short-draft routing patterns offer a compact basis for pre-generation routing ({\S\ref{sec:method-plugin}--\ref{sec:method-framework}}).}

\paragraph{Observation 2: Correct responses exhibit higher {deep-layer} routing alignment across models.}
When a frozen MoE reads external answers in one prefill pass, token-averaged routing entropy drops sharply in deep layers {(around 70\%--84\% depth; Figure~\ref{fig:resp_cap}a)}, indicating specialized execution.
Within this band, {after per-model centering (Obs.~3),} \texttt{Resp.\ Emb.} barely separates same-query correct from incorrect answers, whereas MoE routing aligns \texttt{(1,1)} pairs clearly above \texttt{(1,0)} and \texttt{(0,0)} on both backbones (Figure~\ref{fig:resp_cap}b).
{Cross-query, cross-model transfer ($x_j \neq x_i, m_j \neq m_i$; Figure~\ref{fig:resp_cap}c) stays well above \texttt{Resp.\ Emb.} across mid-to-deep layers (50\%--95\%, motivating \S\ref{sec:method-framework}). Independently, in fixed-model cross-query retrieval ($x_j \neq x_i$), layer-averaged 128d \texttt{R-MoE} surpasses \texttt{R-Emb} by $+8.31$\,pp 15NN-AUC across all four benchmarks (Figure~\ref{fig:obs1_obs3}d).}
\par\vspace{2pt}\noindent\textbf{Takeaway:} \emph{Deep MoE layers capture the execution capabilities exhibited by each response---with correct answers sharing similar capability patterns---enabling single-pass, decode-free verification across external models (\S\ref{sec:method-framework}).}

\paragraph{Observation 3: Raw response routing patterns encode model-specific stylistic bias.}
We finally test whether deep response routing patterns reveal which external LLM authored an answer.
Linear probes readily identify the author model from raw deep routing patterns, and Z-scoring amplifies this signal (Figure~\ref{fig:obs1_obs3}e)---{where uncentered quality aligns strongly with model-style offsets ($\cos{=}0.64$--$0.95$; red badges), creating a shortcut favoring stronger models}.
{Stacking deep Hellinger vectors $\sqrt{p^{(\ell)}}$ into $z(x, y_m)$ raises model-identity accuracy, whereas subtracting each model's training-fold mean, $z(x, y_m) - \bar{z}_m$, returns it near chance across all four benchmarks (Figure~\ref{fig:obs1_obs3}e).}
On OpenSpec-940, {centering lifts both zero-parameter \texttt{(1,1)} vs.\ \texttt{(1,0)} cosine AUROC ($+4.7$\,pp) and linear-probe selection accuracy on \texttt{W>S} ID ($+3.4$\,pp), OOD ($+1.7$\,pp), and lone-winner \texttt{OOD W=1} ($+4.4$\,pp)} (Figure~\ref{fig:obs1_obs3}f).
\par\vspace{2pt}\noindent\textbf{Takeaway:} \emph{Per-model centering makes model identity harder to recover while preserving signals of answer correctness (Eq.~\ref{eq:style-debias}).}

Having made these observations, we build directly on these three properties in Section~\ref{sec:method} to design a drop-in plug-in and a standalone verification cascade.

% ============================================================================
% 4. THE MOER FRAMEWORK
% ============================================================================
\section{The \textsc{MoER} Framework}
\label{sec:method}

\textsc{MoER} uses a frozen sparse MoE as a local routing backbone and extracts only its \texttt{mlp.gate} routing patterns (Figure~\ref{fig:framework}).

\paragraph{Offline Routing Bank.}
Before online routing, both our plug-in (\S\ref{sec:method-plugin}) and standalone cascade (\S\ref{sec:method-framework}) share a one-time offline preparation stage over training-fold logs $\mathcal{D}_{\text{tr}} = \{(x_i, \{y_{i,m}, r_{i,m}, c_{i,m}\}_{m=1}^{M})\}$.
We pass each training query (prompt and short local draft) and each logged candidate response through the frozen MoE in a single decode-free pass to index their routing patterns alongside $(r_{i,m}, c_{i,m})$, and precompute fold-internal statistics (feature centering/scaling, per-model mean patterns $\bar{z}_m$ and grades $\bar{r}_m$, whitening projections, and expected verification costs $\hat{v}_m$).
This produces a shared \emph{Offline Routing Bank} $\mathcal{M}_{\text{train}}$, on top of which we build the MoE-router plug-in (\S\ref{sec:method-plugin}), the standalone \textsc{MoER} cascade (\S\ref{sec:method-framework}), and zero-label new-model onboarding (\S\ref{sec:method-ext}); full implementation constants appear in Appendix Table~\ref{tab:app-hparams}.

\subsection{MoE-Router Plug-In}
\label{sec:method-plugin}

To upgrade an existing predictive router without modifying its architecture, we replace its text-embedding input with a compact query encoding extracted from the frozen MoE.
Specifically, the frozen MoE prefills prompt $x$ ($S_0$) and decodes a short local draft ($S_k$), capturing per-layer Hellinger routing patterns while reading ($\mathbf{g}_0^{(\ell)} = \sqrt{p^{(\ell)}(S_0)}$), while drafting ($\mathbf{g}_k^{(\ell)} = \sqrt{p^{(\ell)}(S_k)}$), and across their read-to-solve shift ($\Delta\mathbf{g}^{(\ell)} = \mathbf{g}_k^{(\ell)} - \mathbf{g}_0^{(\ell)}$).
Aggregating and compressing these routing patterns across layers yields a compact MoE query representation $\phi_q(x)$ (exact weighting and compression details in Appendix~\ref{app:plugin-details}).
After refitting the base router on $\phi_q(x)$ to estimate candidate quality $\hat{p}_m(x)$, it selects
\begin{equation}
\label{eq:step1-select}
m_1 = \arg\max_m \big[\hat p_m(x) - \lambda_1 \hat c_m(x)\big],
\end{equation}
where $\hat c_m(x)$ denotes the estimated cost for candidate $m$ and $\lambda_1$ controls the cost penalty (Appendix~\ref{app:plugin-details} also reports an auxiliary 4-token opening check, Prefix-4).

\subsection{Standalone \textsc{MoER} Cascade}
\label{sec:method-framework}

\begin{algorithm}[t]
\caption{Standalone \textsc{MoER} 3-Hop Cascade}
\label{alg:standalone}
\footnotesize
\begin{algorithmic}[1]
\REQUIRE Query $x$, pool $\{1,\dots,M\}$, routing bank $\mathcal{M}_{\text{train}}$, thresholds $(\{\lambda_h\}_{h=1}^{3}, \{\theta_h\}_{h=1}^{2}, \tau_{\text{skip}})$.
\ENSURE Selected response $y^*$.
\STATE Estimate $\hat{p}_m^{(0)}(x), \hat{c}_m(x)$ via query retrieval (Eq.~\ref{eq:step1-nw})
\STATE Select $m_1$ (Eq.~\ref{eq:step1-select}) and call $m_1 \to y_{m_1}$
\STATE \textbf{if} $\hat{p}_{m_1}^{(0)}(x) \ge \tau_{\text{skip}}$ \textbf{then return} $y_{m_1}$
\STATE Verify $P_{m_1} \gets \hat{P}(x, m_1, y_{m_1})$ (Eqs.~\ref{eq:style-debias}--\ref{eq:kernel-verify}); $\mathcal{A} \gets \{m_1\}$
\FOR{$h = 1$ \textbf{to} $2$}
  \STATE \textbf{if} $\max_{m \in \mathcal{A}} P_m \ge \theta_h$ \textbf{then break}
  \STATE Select backup $m \notin \mathcal{A}$ (Eq.~\ref{eq:prog-cascade}) and call $m \to y_m$
  \STATE Verify $P_m \gets \hat{P}(x, m, y_m)$ (Eqs.~\ref{eq:style-debias}--\ref{eq:kernel-verify}); $\mathcal{A} \gets \mathcal{A} \cup \{m\}$
\ENDFOR
\STATE \textbf{return} $y_{m^*}$ where $m^* = \arg\max_{m \in \mathcal{A}} P_m$
\end{algorithmic}
\end{algorithm}

\noindent\textbf{Overview.} Drawing on model cascades~\citep{chen2023frugalgpt} and unified routing and cascading~\citep{dekoninck2025unified}, \textsc{MoER} incorporates Observations~1--3 into a three-step cascade. Step~1 selects an initial external model and calls it to answer the query. Step~2 assesses whether the returned answer is reliable. Step~3 uses the verification score to decide whether to stop or call another model and verify its answer. Each query requires at most $T{=}3$ external calls in total: the initial call and up to two backup calls. After verification, \textsc{MoER} returns the highest-scoring answer among those obtained (Algorithm~\ref{alg:standalone}).

\paragraph{Step~1: Training-free query retrieval (Obs.~1).}
We concatenate the prompt and short-draft Hellinger routing vectors from the deeper half (50\%--100\%) of the frozen MoE:
\[
u(x) = \bigl[\mathbf{g}_0^{(\ell)},\,\mathbf{g}_k^{(\ell)}\bigr]_{\ell \ge L/2}.
\]
To compare fine-grained routing patterns across queries (Obs.~1), we center and scale each coordinate of $u(x)$~\citep{vandenberg2006centering}, then normalize the resulting vector to unit length:
\begin{subequations}
\begin{equation}
\label{eq:query-normalization}
q(x) = \mathrm{unit}\!\left((u(x)-\bar{u}_{\mathrm{tr}})\odot\sigma_{\mathrm{tr}}^{-0.8}\right).
\end{equation}
Here $\bar{u}_{\mathrm{tr}}$ and $\sigma_{\mathrm{tr}}$ are the coordinatewise training-fold mean and standard deviation, $\odot$ denotes elementwise multiplication, and $\mathrm{unit}(v)=v/\lVert v\rVert_2$.
Using the normalized query vectors from Eq.~\eqref{eq:query-normalization}, we estimate each candidate's quality and cost by Nadaraya--Watson retrieval~\citep{nadaraya1964estimating,watson1964smooth} over $\mathcal{M}_{\text{train}}$ with temperature $\tau_q > 0$:
\begin{equation}
\label{eq:step1-nw}
\begin{aligned}
w_j(x) &= \frac{\exp(\langle q(x), q(x_j)\rangle / \tau_q)}{\sum_{j'} \exp(\langle q(x), q(x_{j'})\rangle / \tau_q)}, \\
\hat{p}_m^{(0)}(x) &= \sum_j w_j(x)\,r_{j,m}, \\
\hat{c}_m(x) &= \sum_j w_j(x)\,c_{j,m}.
\end{aligned}
\end{equation}
\end{subequations}
Plugging $\hat{p}_m^{(0)}(x)$ and $\hat{c}_m(x)$ into Eq.~\eqref{eq:step1-select}, \textsc{MoER} dispatches $x$ to $m_1$ for the initial answer $y_{m_1}$.

\paragraph{Step~2: Kernel-based answer verification (Obs.~2 and~3).}
Each frozen verifier MoE $s$ reads the query and returned answer in one decode-free prefill, pooling deep-layer routing patterns over the answer body and ending into $z^{(s)}$. To reduce model-specific style offsets, we subtract the answering model's mean $\bar z_m^{(s)}$, whiten with $W^{(s)}$, and normalize:
\begin{equation}
\label{eq:style-debias}
\tilde z^{(s)}(x,y_m) = \mathrm{unit}\!\left(W^{(s)}(z^{(s)}-\bar z_m^{(s)})\right).
\end{equation}
We estimate $\bar z_m^{(s)}$ and $W^{(s)}$ from unlabeled training responses.
\textbf{Single-MoE} reuses the query backbone (omitting the superscript $(s)$ so $\tilde z = \tilde z(x, y_m)$); \textbf{Multi-MoE} combines two MoE families by replacing $\langle \tilde z, \tilde z_j \rangle$ with the two-backbone mean cosine similarity inside the unit-vector distance $\|\tilde z - \tilde z_j\|_2 = \sqrt{2(1 - \langle \tilde z, \tilde z_j \rangle)}$.
For $q=q(x)$ and $\tilde z$, the verifier compares the answer with all historical answers across models in $\mathcal{M}_{\mathrm{train}}$, giving greater weight to those from similar queries:
\begin{equation}
\label{eq:kernel-verify}
\begin{aligned}
K_j &= \bigl(1 + e^{-\gamma_q \|q-q_j\|_2}\bigr)
         e^{-\gamma_r \|\tilde z-\tilde z_j\|_2}, \\[2pt]
\hat{P}(x,m,y_m) &= \mathrm{clip}_{[0,1]}\!\Bigl(\bar r_m + \sum\nolimits_j \alpha_j K_j\Bigr).
\end{aligned}
\end{equation}
Here $j$ indexes logged query--answer pairs $(x_j, m_j)$ across all models in $\mathcal{M}_{\mathrm{train}}$, with query encoding $q_j$ and debiased answer encoding $\tilde z_j$. The verifier adjusts model $m$'s mean score $\bar r_m$ using weights $\alpha_j$ fitted to historical score residuals, and sets the query and answer kernel scales $\gamma_q$ and $\gamma_r$ from training-fold distances (implementation details in Appendix Table~\ref{tab:app-hparams}).

\paragraph{Step~3: Progressive 3-hop cascade ($A{\to}B{\to}C$).}
After calling $m_1$ via Eq.~\eqref{eq:step1-select}, \textsc{MoER} returns its answer directly if $\hat p_{m_1}^{(0)}(x)\ge\tau_{\mathrm{skip}}$. Otherwise, writing $P_m = \hat{P}(x, m, y_m)$, it verifies the answer and initializes the called-model set $\mathcal{A} = \{m_1\}$. At hop $h\in\{1,2\}$, the cascade stops if the best verified score $\max_{m\in\mathcal{A}} P_m$ reaches $\theta_h$. If it falls short, we select and verify a backup from outside $\mathcal{A}$:
\begin{equation}
\label{eq:prog-cascade}
m_{h+1}^* = \arg\max_{m \notin \mathcal{A}}\Big[\hat{p}_m^{(0)}(x) - \lambda_{h+1}\,\big(\hat{c}_m(x) + \hat{v}_m\big)\Big],
\end{equation}
where $\hat v_m$ is the estimated verification cost. A more expensive backup outranks a cheaper one only if its expected quality gain outweighs the weighted difference in generation and verification costs. As $\lambda_{h+1}$ decreases across hops, expected quality carries more weight in the choice. The cascade returns the highest-scoring verified answer after at most $T{=}3$ calls and charges for all generation and verification performed.

\subsection{Onboarding of New Models}
\label{sec:method-ext}

\begin{figure*}[t]
\centering
\includegraphics[width=0.96\textwidth]{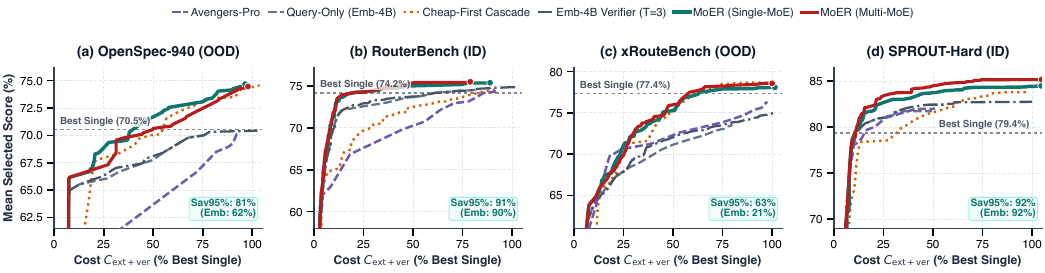}
\caption{\textbf{Retrospective cost--score frontiers ($C_{\text{ext+ver}}$) on four representative settings.} Mean selected score versus cost normalized to \textbf{Best-Single} (dashed) on two OOD and two ID splits (all 7 splits in Table~\ref{tab:cascade-macro}). Badges compare Single-MoE ($T{=}3$) Sav95\% against query-only \texttt{Emb-4B}; \textsc{MoER} lifts both low- and matched-budget frontiers and surpasses Best-Single across all panels.}
\label{fig:exp-pareto}
\end{figure*}

When a model joins the pool, we have no historical grades for its answers. We can, however, ask it to answer queries for which other models have already been graded.
Using pairs of graded answers to the same query, we learn a predictor $f_\Delta$ that maps a difference in standardized answer routing vectors to a difference in grades.
For each such query $x$, let $\mathcal S$ be the set of graded peers, $r_{m'}$ the grade of peer $m'$, and $\Delta z_{m'}$ the new model's standardized answer routing vector minus that peer's vector.
Each peer then supplies an estimate of the new model's grade. We average these estimates:
\begin{equation}
\label{eq:lomo}
\tilde{r}_{\text{new}}(x) = \mathrm{clip}_{[0,1]}\!\Big(\tfrac{1}{|\mathcal{S}|}\!\sum_{m'\in\mathcal{S}}\!\big[r_{m'} + f_\Delta(\Delta z_{m'})\big]\Big),
\end{equation}
We train the query router on these estimated grades alongside the observed grades of existing models. It can then select the new model for future queries before any answer is generated.
We evaluate this procedure by holding out Gemma-3-27B on OpenSpec-940 and GPT-4 on RouterBench (Figure~\ref{fig:exp-lomo-controls}a, Appendix Table~\ref{tab:app-lomo}).

% ============================================================================
% 5. EXPERIMENTS
% ============================================================================
\section{Experiments}
\label{sec:exp}

In this section, we validate both the MoE-router plug-in (\S\ref{sec:exp-plugin}) and the standalone \textsc{MoER} cascade (\S\ref{sec:exp-cascade}), followed by zero-label onboarding, readout controls, and scaling (\S\ref{sec:exp-lomo-controls}).

\subsection{Experimental Setup}
\label{sec:exp-setup}

\paragraph{Benchmarks and protocol.}
Our main evaluation spans \textbf{7 settings} across the four benchmarks from Section~\ref{sec:mechanisms}. The four in-distribution (ID) settings use 5-fold CV on OpenSpec-940, RouterBench-2K, and SPROUT-Hard, plus the xRouteBench test split.
The three out-of-distribution (OOD) settings use leave-one-domain-out (LODO) evaluation: we hold out each domain in turn for testing and fit the router on the remaining domains. The held-out unit is a domain on OpenSpec-940, a task family on RouterBench, and a task on xRouteBench.
All training means, ZCA matrices, similarity weights, and ex-ante verification costs $\hat{v}_m$ are computed strictly inside training folds (Appendix~\ref{app:impl}).

\paragraph{Baselines.}
We benchmark twelve 2024--2026 predictive routers: ten core routers plus UniRoute \citep{jitkrittum2026uniroute} and our cost-aware pairwise adaptation of EquiRouter \citep{lai2026equirouter} (Appendix Tables~\ref{tab:app-hparams} and~\ref{tab:exp-plugin}).
We also include seven strong comparators: Query-Only (\texttt{Emb-4B}), Draft-4 Dense (10,240d white-box hidden states from \texttt{Qwen3-30B-A3B}, inspired by \citet{varshney2026prefill}), FrugalGPT \citep{chen2023frugalgpt} (cost-ordered $T{=}3$ cascade with a learned \texttt{Emb-4B} query--response scoring head and greedy threshold stopping), AutoMix \citep{aggarwal2024automix} (cost-ordered $T{=}3$ cascade with an OOF-calibrated Bayesian POMDP meta-verifier and Bellman escalation/skipping), Cheap-First (\textsc{MoER} Ver.; starting from the cheapest model under \textsc{MoER}'s Single-MoE verifier, up to $T{=}3$), and Cascade Routing (\texttt{Emb-4B}) \citep{dekoninck2025unified} evaluated under both $T{=}2$ and the identical $T{=}3$ progressive cascade policy (plus a matched 0-HP \texttt{Emb-4B} kernel control).

\paragraph{Cost ledger.}
Primary frontiers bill $C_{\text{ext+ver}}$ (provider USD prices on public suites, active FLOPs on OpenSpec-940, plus realized Step~2 prefill charges $v_m$), while Section~\ref{sec:exp-cascade} separately audits end-to-end cost $C_{\text{end}}$ (adding query overhead $C_q$) and prospective validation-selected policies.

\paragraph{Metrics.}
Against \textbf{Best-Single} (score $a_{\text{BS}}$, cost $c_{\text{BS}}$), let $A(c)$ denote the Pareto-frontier score at cost budget $c$ and $c_{\text{lo}}$ the cheapest model's cost; we report \textbf{AIQ} (normalized area under $A(c)$ on $[c_{\text{lo}}, c_{\text{BS}}]$), \textbf{Score@BS} ($A(c_{\text{BS}})$), and \textbf{Sav95\%} (cost saved at $0.95\,a_{\text{BS}}$).
We also track within-model ranking AUROC before and after verification (\textbf{ML-AUROC} / \textbf{VerAUC}; Appendix~\ref{app:impl}).

\subsection{MoE-Router Plug-In: Upgrading Existing Routers}
\label{sec:exp-plugin}

\begin{table*}[t]
\centering
\scriptsize
\setlength{\tabcolsep}{2.2pt}
\renewcommand{\arraystretch}{0.86}
\caption{\textbf{Retrospective cost--score frontiers ($C_{\text{ext+ver}}$) across four benchmarks (4 ID + 3 OOD; \texttt{SPROUT-H}: SPROUT-Hard).} We report \textbf{AIQ} (\%), \textbf{Score@BS} (\textbf{S@BS}, \%), and unweighted 7-split means including \textbf{Sav95\%}. Standalone \textsc{MoER} ($T{=}3$) uses \texttt{Qwen3-30B-A3B} (Single-MoE) or adds \texttt{Gemma-4-26B-A4B} (Multi-MoE, billing both). Full 12-router plug-in, prospective, and $C_{\text{end}}$ results appear in Tables~\ref{tab:exp-plugin}, \ref{tab:app-prospective}, and~\ref{tab:app-cend}.}
\label{tab:cascade-macro}
\vspace{1pt}
\resizebox{\textwidth}{!}{%
\begin{tabular}{l cc@{\hspace{4pt}}cc @{\hspace{6pt}} cc@{\hspace{4pt}}cc @{\hspace{6pt}} cc@{\hspace{4pt}}cc @{\hspace{6pt}} cc @{\hspace{7pt}} ccc}
\toprule
& \multicolumn{4}{c}{\textbf{OpenSpec-940 (ours)}} & \multicolumn{4}{c}{\textbf{RouterBench}} & \multicolumn{4}{c}{\textbf{xRouteBench}} & \multicolumn{2}{c}{\textbf{SPROUT-H}} & \multicolumn{3}{c}{\textbf{7-Split Mean}} \\
\cmidrule(lr){2-5}\cmidrule(lr){6-9}\cmidrule(lr){10-13}\cmidrule(lr){14-15}\cmidrule(lr){16-18}
& \multicolumn{2}{c}{\textbf{ID}} & \multicolumn{2}{c}{\textbf{OOD}} & \multicolumn{2}{c}{\textbf{ID}} & \multicolumn{2}{c}{\textbf{OOD}} & \multicolumn{2}{c}{\textbf{ID}} & \multicolumn{2}{c}{\textbf{OOD}} & \multicolumn{2}{c}{\textbf{ID}} & \multicolumn{3}{c}{\textbf{All (4 ID + 3 OOD)}} \\
\cmidrule(lr){2-3}\cmidrule(lr){4-5}\cmidrule(lr){6-7}\cmidrule(lr){8-9}\cmidrule(lr){10-11}\cmidrule(lr){12-13}\cmidrule(lr){14-15}\cmidrule(lr){16-18}
\textbf{Method} & AIQ & S@BS & AIQ & S@BS & AIQ & S@BS & AIQ & S@BS & AIQ & S@BS & AIQ & S@BS & AIQ & S@BS & AIQ & S@BS & Sav95\% \\
\midrule
\textbf{Best-Single (Fixed Reference)} & -- & 70.5 & -- & 70.5 & -- & 74.2 & -- & 74.2 & -- & 80.5 & -- & 77.4 & -- & 79.4 & -- & 75.23 & 0.0 \\
\midrule
\multicolumn{18}{l}{\textit{Query-Only MoE-Router Plug-In (0-Emb Replacement, denoted MoE Plug-In): 10-Router Mean \& Representative 2024--2026 Routers}} \\
10-Router Mean (Base, \texttt{Emb-4B}) & 65.6 & 69.5 & 64.3 & 69.1 & 69.4 & 74.1 & 62.6 & 73.5 & 72.3 & 78.3 & 71.0 & 74.8 & 80.0 & 81.5 & 69.32 & 74.40 & 39.0 \\
\quad $+$ Jensen Cost Control (Ctrl) & 66.2 & 69.4 & 65.0 & 69.1 & 72.4 & 74.1 & 69.1 & 73.5 & 72.4 & 78.3 & 70.7 & 74.8 & 80.5 & 81.8 & 70.91 & 74.42 & 50.1 \\
\rowcolor{moetintgray}
\quad $+$ MoE Plug-In & 67.9 & 69.9 & 65.8 & 70.5 & 72.1 & 73.7 & 70.3 & 73.5 & 73.3 & 78.4 & 71.5 & 75.5 & 80.7 & 82.0 & 71.66 & 74.78 & 57.7 \\
\cmidrule(lr){1-18}
RouterDC (NeurIPS'24) & 66.9 & 71.3 & 65.4 & 69.8 & 65.8 & 73.9 & 61.8 & 74.2 & 71.6 & 80.6 & 70.2 & 74.5 & 78.4 & 79.9 & 68.58 & 74.88 & 34.8 \\
\rowcolor{moetintgray}
\quad $+$ MoE Plug-In & 67.6 & 70.5 & 63.9 & 69.8 & 72.2 & 74.2 & 71.2 & 74.2 & 72.2 & 80.0 & 71.5 & 77.3 & 80.1 & 81.1 & 71.24 & 75.31 & 54.3 \\
RouteLLM (ICLR'25) & 66.8 & 71.4 & 62.9 & 68.1 & 67.5 & 74.9 & 61.0 & 74.2 & 71.3 & 78.6 & 73.0 & 76.5 & 80.1 & 81.5 & 68.95 & 75.02 & 40.0 \\
\rowcolor{moetintgray}
\quad $+$ MoE Plug-In & 69.4 & 71.4 & 66.2 & 71.3 & 72.0 & 74.3 & 68.2 & 71.6 & 71.3 & 78.7 & 71.7 & 75.6 & 78.6 & 79.7 & 71.05 & 74.65 & 56.4 \\
GraphRouter (ICLR'25) & 64.4 & 68.0 & 63.6 & 69.6 & 69.6 & 74.3 & 63.8 & 73.9 & 72.7 & 77.3 & 71.1 & 74.7 & 80.3 & 81.8 & 69.36 & 74.24 & 34.7 \\
\rowcolor{moetintgray}
\quad $+$ MoE Plug-In & 66.7 & 68.4 & 66.4 & 70.0 & 72.4 & 74.1 & 71.0 & 74.1 & 73.9 & 77.7 & 70.9 & 74.9 & 81.3 & 82.5 & 71.80 & 74.52 & 56.0 \\
IRT-Router (ACL'25) & 65.8 & 69.9 & 64.4 & 69.8 & 70.8 & 74.1 & 64.0 & 73.8 & 72.7 & 78.5 & 71.2 & 75.8 & 80.7 & 82.4 & 69.93 & 74.89 & 42.2 \\
\rowcolor{moetintgray}
\quad $+$ MoE Plug-In & 69.0 & 71.2 & 65.6 & 70.3 & 72.8 & 74.1 & 70.7 & 73.6 & 74.3 & 78.8 & 71.4 & 75.9 & 81.5 & 82.9 & 72.18 & 75.26 & 61.0 \\
JiSi-Retrieval (2026) & 67.4 & 69.9 & 64.3 & 69.9 & 68.8 & 73.0 & 63.6 & 73.4 & 72.6 & 77.3 & 70.7 & 74.1 & 80.1 & 81.5 & 69.64 & 74.16 & 37.0 \\
\rowcolor{moetintgray}
\quad $+$ MoE Plug-In & 67.5 & 69.5 & 66.6 & 70.4 & 72.1 & 73.7 & 70.2 & 73.9 & 73.3 & 77.1 & 70.8 & 74.0 & 80.9 & 82.2 & 71.61 & 74.42 & 53.0 \\
UniRoute (ICLR'26) & 68.8 & 70.4 & 66.4 & 71.2 & 69.3 & 74.3 & 63.4 & 74.2 & 72.5 & 80.2 & 71.5 & 74.8 & 80.4 & 82.0 & 70.32 & 75.28 & 45.9 \\
\rowcolor{moetintgray}
\quad $+$ MoE Plug-In & 70.3 & 71.3 & 66.3 & 69.3 & 72.5 & 74.0 & 71.4 & 74.2 & 74.2 & 79.0 & 70.5 & 74.0 & 81.5 & 82.9 & 72.39 & 74.94 & 62.1 \\
EquiRouter (NeurIPS'26, local) & 70.7 & 71.5 & 68.1 & 71.7 & 71.3 & 74.1 & 64.2 & 73.9 & 72.6 & 78.3 & 72.0 & 76.2 & 80.7 & 82.4 & 71.38 & 75.44 & 54.4 \\
\rowcolor{moetintgray}
\quad $+$ MoE Plug-In & 69.5 & 70.1 & 67.4 & 70.2 & 73.0 & 74.5 & 70.9 & 73.8 & 74.1 & 78.5 & 71.0 & 75.1 & 81.6 & 83.0 & 72.51 & 75.03 & 64.5 \\
\midrule
\multicolumn{18}{l}{\textit{Upgraded Query-Only, Draft-4 Dense, and Cascading Baselines}} \\
Query-Only (\texttt{Emb-4B}) & 71.7 & 73.0 & 68.1 & 70.3 & 73.1 & 74.7 & 69.2 & 74.1 & 73.3 & 78.0 & 70.2 & 73.6 & 80.7 & 81.8 & 72.32 & 75.07 & 62.3 \\
Draft-4 Dense & 72.2 & 73.2 & 68.1 & 69.5 & 73.1 & 74.3 & 72.1 & 74.0 & 75.1 & 79.5 & 72.1 & 74.6 & 81.2 & 82.3 & 73.41 & 75.34 & 75.2 \\
FrugalGPT (\texttt{Emb-4B}, $T{=}3$) & 67.6 & 71.0 & 66.6 & 70.8 & 68.0 & 74.2 & 67.2 & 74.2 & 71.3 & 80.5 & 71.5 & 77.4 & 78.5 & 79.9 & 70.10 & 75.41 & 44.5 \\
AutoMix (POMDP, \texttt{Emb-4B}, $T{=}3$) & 67.3 & 70.9 & 66.8 & 70.5 & 67.6 & 74.2 & 66.1 & 74.2 & 71.1 & 80.5 & 71.3 & 77.4 & 78.5 & 79.7 & 69.81 & 75.32 & 42.4 \\
Cheap-First (\textsc{MoER} Ver., $T{=}3$) & 72.2 & 76.5 & 69.9 & 74.4 & 71.3 & 74.5 & 69.3 & 73.5 & 73.3 & 81.2 & 73.3 & \textbf{78.7} & 80.2 & 83.8 & 72.77 & 77.53 & 67.6 \\
Cascade Routing (\texttt{Emb-4B}, $T{=}2$) & 72.2 & 73.4 & 68.1 & 70.3 & 73.1 & 74.8 & 69.3 & 74.1 & 73.5 & 79.2 & 70.4 & 74.6 & 81.1 & 82.5 & 72.51 & 75.56 & 61.9 \\
Cascade Routing (\texttt{Emb-4B}, $T{=}3$) & 71.8 & 73.4 & 68.3 & 70.4 & 73.2 & 74.8 & 69.4 & 74.1 & 73.6 & 79.9 & 70.8 & 75.0 & 81.2 & 82.8 & 72.60 & 75.78 & 63.5 \\
\midrule
\multicolumn{18}{l}{\textit{Standalone \textsc{MoER} Framework (Zero Text Embeddings, 0-Train Step~1, 0-HP Step~2 Kernel)}} \\
\rowcolor{moetintteal}
\textbf{\textsc{MoER} (Single-MoE, $T{=}3$)} & \textbf{74.5} & 77.0 & \textbf{71.2} & \textbf{74.7} & 74.3 & 75.4 & 72.2 & 74.1 & 75.5 & 81.8 & 74.0 & 78.1 & 82.4 & 84.4 & 74.87 & 77.94 & 79.7 \\
\rowcolor{moetintteal}
\textbf{\textsc{MoER} (Multi-MoE, $T{=}3$)} & 74.4 & \textbf{78.0} & 70.5 & 74.5 & \textbf{74.4} & \textbf{75.5} & \textbf{72.5} & \textbf{74.5} & \textbf{75.8} & \textbf{82.4} & \textbf{74.2} & 78.6 & \textbf{83.2} & \textbf{85.2} & \textbf{75.01} & \textbf{78.38} & \textbf{79.8} \\
\bottomrule
\end{tabular}%
}
\end{table*}

\paragraph{MoE routing as a plug-in.}
Replacing text embeddings with frozen MoE routing improves cost efficiency across all twelve routers---even beyond the calibrated cost-control baseline (\texttt{Ctrl}, which adds only Jensen-calibrated cost prediction on \texttt{Emb-4B})---with modest gains at the Best-Single budget (Table~\ref{tab:cascade-macro}; Appendix Table~\ref{tab:exp-plugin}). An offline shortlist check finds that answer prefixes improve selection, motivating answer verification.

\subsection{\textsc{MoER} Framework: Selective Cascading and Ablations}
\label{sec:exp-cascade}

\begin{figure*}[t]
\centering
\includegraphics[width=0.96\textwidth]{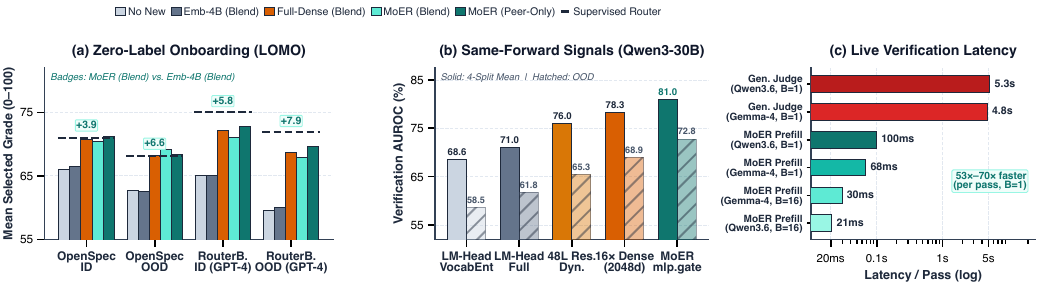}
\caption{\textbf{Zero-label onboarding, same-forward internal signals, and verification latency.} \textbf{(a)}~LOMO onboarding of unseen Gemma-3-27B and GPT-4 with zero newcomer grades (dashed: supervised full-pool router; \texttt{No New}: pool without newcomer; Table~\ref{tab:app-lomo}). \textbf{(b)}~Standalone \texttt{Qwen3-30B-A3B} readouts across four splits (solid: 4-split VerAUC; hatched: OOD VerAUC; Table~\ref{tab:app-internals}). \textbf{(c)}~Single-pass latency (log scale, 32 OpenSpec-940 cases; Table~\ref{tab:app-workloads}).}
\label{fig:exp-lomo-controls}
\end{figure*}

\paragraph{Selective cascading.}
Under the same progressive policy, moving from one to three calls improves AIQ more with \textsc{MoER} than with \texttt{Emb-4B}, while fixed-order \texttt{Emb-4B} cascades (FrugalGPT: $70.10\%$ AIQ / $44.5\%$ Sav95\%; AutoMix POMDP: $69.81\%$ / $42.4\%$) trail both query-routed Cascade Routing ($72.60\%$) and \textsc{MoER} ($74.87$--$75.01\%$) because every query enters a fixed cheap tier under a weaker semantic verifier ($68.7$--$69.5\%$ vs.\ $83.7$--$85.0\%$ VerAUC). Multi-MoE exceeds Best-Single at the same budget on all seven retrospective splits (Table~\ref{tab:cascade-macro}; Appendix Figure~\ref{fig:app-multihop}).

\begin{table*}[t]
\centering
\small
\caption{\textbf{Key cascade ablations.} Values average seven splits, with costs including external calls and verification. All variants use three hops unless indicated. Appendix Table~\ref{tab:app-ablation} reports the full ablation and verifier comparison.}
\label{tab:exp-ablation}
\vspace{2pt}
\begin{tabular*}{\textwidth}{@{\extracolsep{\fill}}lcccccc@{}}
\toprule
\textbf{Variant} & VerAUC & AIQ & OOD & S@BS & Sav95\% & $\ge$BS \\
\midrule
Cheap-First + Single-MoE Ver.\ ($T{=}3$) & 83.70 & 72.77 & 70.82 & 77.53 & 67.6 & 6/7 \\
Multi-MoE w/o ending tokens (\texttt{body} only) & 83.62 & 74.55 & 71.94 & 77.82 & 80.2 & 7/7 \\
Multi-MoE w/o ZCA Whitening & 84.38 & 74.67 & 72.00 & 78.19 & 78.9 & 6/7 \\
\textsc{MoER} (Single-MoE / Multi-MoE, $T{=}2$) & 83.70/84.95 & 74.72/74.83 & 72.24/72.15 & 77.67/78.00 & 79.6/79.1 & 6/7 / 7/7 \\
\midrule
\rowcolor{moetintteal}
\textbf{\textsc{MoER} (Single-MoE, 0-HP, $T{=}3$)} & 83.70 & 74.87 & \textbf{72.47} & 77.94 & 79.7 & 6/7 \\
\rowcolor{moetintteal}
\textbf{\textsc{MoER} (Multi-MoE, 0-HP, $T{=}3$)} & \textbf{84.95} & \textbf{75.01} & 72.40 & \textbf{78.38} & 79.8 & \textbf{7/7} \\
\bottomrule
\end{tabular*}
\end{table*}

\paragraph{Ablations.}
Query-based dispatch improves AIQ over Cheap-First with the same verifier. Conclusion tokens account for the largest AUROC gain among the feature ablations (Table~\ref{tab:exp-ablation}; Appendix Table~\ref{tab:app-ablation}).

\paragraph{Held-out performance and cost.}
With thresholds fixed inside training folds, Single-MoE exceeds Best-Single on average at $57.4\%$ of its cost when capping training-fold budget at $50\%$ of Best-Single (50\%-BS target; Appendix Table~\ref{tab:app-prospective}). MoE routing also improves verification under matched costs. Including measured query overhead, the retrospective Multi-MoE frontier saves $77.3\%$ at 95\% of Best-Single score (Appendix Table~\ref{tab:app-cend}).

\subsection{Zero-Label Onboarding, Readout Controls, and Scaling}
\label{sec:exp-lomo-controls}

\paragraph{Onboarding unseen models.}
With unlabeled newcomer responses and graded peers, \textsc{MoER} recovers $87.2\%$ of the pooled supervised routing gain on held-out Gemma-3-27B and GPT-4 (Figure~\ref{fig:exp-lomo-controls}a; Appendix Table~\ref{tab:app-lomo}).

\paragraph{Readout, latency, and scaling.}
On the same forward pass, gate patterns verify answers better than dense or output-head (\texttt{lm\_head} NLL/entropy) features. Decode-free verification takes $68$--$100$\,ms per answer at batch~1 (Figure~\ref{fig:exp-lomo-controls}b--c). The backbone sweep shows stronger verification with finer-grained MoEs and limited benefit from larger text embeddings for OOD query ranking (Appendix Table~\ref{tab:app-scaling}).

\subsection{Positioning Against Related Work}
\label{sec:positioning}
Recent work explores adjacent parts of internal-state routing and MoE probing, differing in \emph{what the local model reads}, \emph{whose answer it scores}, and \emph{what external decision changes} (full taxonomy in Appendix~\ref{sec:related}, Table~\ref{tab:app-related}).

\paragraph{Static MoE embeddings and intra-model probes.}
\textsc{MoEE} \citep{li2025moee} extracts frozen MoE router weights as general text embeddings without selecting or verifying external LLMs.
Concurrent studies read internal MoE routing entropy or logits to detect a model's \emph{own} hallucinations (\textsc{InnerExpert} \citep{fonseca2026innerexpert}) or intervene on its own reasoning steps (\textsc{RouteVerify} \citep{du2026routeverify}).
In contrast, \textsc{MoER} reads a frozen MoE backbone's style-debiased routing patterns to evaluate \emph{competing external black-box models} and drive costed 3-hop escalation.

\paragraph{Dense prefill routers and post-generation cascades.}
\textsc{SharedTrunkNet} \citep{varshney2026prefill} and \textsc{ScoutRoute} \citep{pandhare2026scoutroute} predict external model competence before generation from wide dense hidden states or logits.
\textsc{MoER} instead carries $8\times$--$22\times$ narrower per-layer sparse routing patterns into zero-hyperparameter post-generation verification and zero-label onboarding.
On the verification side, \textsc{Lookahead} \citep{huang2025lookahead} predicts latent responses before generation, \textsc{LLM-Blender} \citep{jiang2023llmblender} trains a pairwise cross-encoder, and \citet{dekoninck2025unified} unify routing with cascading; \textsc{MoER} supplies a compact, style-debiased frozen-routing verifier tailored to online single-answer progressive escalation.

% ============================================================================
% 6. CONCLUSION AND LIMITATIONS
% ============================================================================
\section{Conclusion and Limitations}
\label{sec:conclusion}

Frozen MoE routing patterns help select external models from queries and verify their answers in a single forward pass. Across four benchmarks, these features improved all twelve plug-in routers, and our standalone \textsc{MoER} 3-hop cascade---combining training-free query retrieval with a zero-hyperparameter single-kernel verifier---reached $84.95\%$ verification AUROC and surpassed Best-Single on all seven splits.

\paragraph{Limitations.}
Query-only routing did not consistently beat Best-Single. Under domain shift, frozen policies can slightly miss budget or quality targets without validation buffers, and gains at higher budgets often require two or three external calls (Appendix Table~\ref{tab:app-prospective}).
Local MoE backbones require memory and add latency (though Single-MoE reuses one 3B-active model and Multi-MoE loads only two). Building the routing bank requires logged answers, and onboarding a new model still needs unlabeled responses and graded peers.
Our main cascade uses softmax-gated MoEs on single-turn, graded tasks; equal-width dense projections and multi-turn or subjective tasks remain open.

\paragraph{Code and benchmark availability.}
We will publicly release the code upon acceptance of the paper. The release will include the MoER implementation, experiment scripts, and OpenSpec-940 manifest.

\section*{Impact Statement}
\textsc{MoER} lowers serving cost when external decoding savings exceed local MoE overhead.
Because providers differ in refusal and privacy policies, deployments should apply uniform safety and privacy checks across candidates.

\bibliographystyle{unsrtnat}
\bibliography{references}

\begin{thebibliography}{63}
\providecommand{\natexlab}[1]{#1}
\providecommand{\url}[1]{\texttt{#1}}
\expandafter\ifx\csname urlstyle\endcsname\relax
  \providecommand{\doi}[1]{doi: #1}\else
  \providecommand{\doi}{doi: \begingroup \urlstyle{rm}\Url}\fi

\bibitem[Hu et~al.(2024)Hu, Bieker, Li, Jiang, Keigwin, Ranganath, Keutzer, and
  Upadhyay]{hu2024routerbench}
Qitian~Jason Hu, Jacob Bieker, Xiuyu Li, Nan Jiang, Benjamin Keigwin, Gaurav
  Ranganath, Kurt Keutzer, and Shriyash~Kaustubh Upadhyay.
\newblock {RouterBench}: A benchmark for multi-{LLM} routing system.
\newblock \emph{arXiv preprint arXiv:2403.12031}, 2024.

\bibitem[Dekoninck et~al.(2025)Dekoninck, Baader, and
  Vechev]{dekoninck2025unified}
Jasper Dekoninck, Maximilian Baader, and Martin Vechev.
\newblock A unified approach to routing and cascading for {LLMs}.
\newblock In \emph{International Conference on Machine Learning (ICML)}, 2025.

\bibitem[Chang et~al.(2026)Chang, Wu, Tan, and Feng]{jiangeng2026systematic}
Jiangeng Chang, Xingyu Wu, KC~Tan, and Mengling Feng.
\newblock A systematic survey of large language model routing.
\newblock In \emph{Findings of the Association for Computational Linguistics:
  EMNLP}, pages 44102--44134, 2026.

\bibitem[Moslem and Kelleher(2026)]{moslem2026survey}
Yasmin Moslem and John~D. Kelleher.
\newblock Dynamic model routing and cascading for efficient {LLM} inference: A
  survey.
\newblock \emph{Transactions on Machine Learning Research (TMLR)}, 2026.

\bibitem[Ding et~al.(2024)Ding, Mallick, Wang, Sim, Mukherjee, R{\"u}hle,
  Lakshmanan, and Awadallah]{ding2024hybridllm}
Dujian Ding, Ankur Mallick, Chi Wang, Robert Sim, Subhabrata Mukherjee, Victor
  R{\"u}hle, Laks V.~S. Lakshmanan, and Ahmed~Hassan Awadallah.
\newblock Hybrid {LLM}: Cost-efficient and quality-aware query routing.
\newblock In \emph{International Conference on Learning Representations
  (ICLR)}, 2024.

\bibitem[Ong et~al.(2025)Ong, Almahairi, Wu, Chiang, Wu, Gonzalez, Kadous, and
  Stoica]{ong2025routellm}
Isaac Ong, Amjad Almahairi, Vincent Wu, Wei-Lin Chiang, Tianhao Wu, Joseph~E.
  Gonzalez, M.~Waleed Kadous, and Ion Stoica.
\newblock {RouteLLM}: Learning to route {LLMs} from preference data.
\newblock In \emph{International Conference on Learning Representations
  (ICLR)}, 2025.

\bibitem[Chen et~al.(2024{\natexlab{a}})Chen, Zaharia, and
  Zou]{chen2023frugalgpt}
Lingjiao Chen, Matei Zaharia, and James Zou.
\newblock {FrugalGPT}: How to use large language models while reducing cost and
  improving performance.
\newblock \emph{Transactions on Machine Learning Research (TMLR)},
  2024{\natexlab{a}}.

\bibitem[Gupta et~al.(2024)Gupta, Narasimhan, Jitkrittum, Rawat, Menon, and
  Kumar]{gupta2024cascades}
Neha Gupta, Harikrishna Narasimhan, Wittawat Jitkrittum, Ankit~Singh Rawat,
  Aditya~Krishna Menon, and Sanjiv Kumar.
\newblock Language model cascades: Token-level uncertainty and beyond.
\newblock In \emph{International Conference on Learning Representations
  (ICLR)}, 2024.

\bibitem[Jiang et~al.(2023)Jiang, Ren, and Lin]{jiang2023llmblender}
Dongfu Jiang, Xiang Ren, and Bill~Yuchen Lin.
\newblock {LLM-Blender}: Ensembling large language models with pairwise ranking
  and generative fusion.
\newblock In \emph{Proceedings of the 61st Annual Meeting of the Association
  for Computational Linguistics (ACL)}, pages 14165--14178, 2023.

\bibitem[Zheng et~al.(2023)Zheng, Chiang, Sheng, Zhuang, Wu, Zhuang, Lin, Li,
  Li, Xing, Zhang, Gonzalez, and Stoica]{zheng2023judging}
Lianmin Zheng, Wei-Lin Chiang, Ying Sheng, Siyuan Zhuang, Zhanghao Wu, Yonghao
  Zhuang, Zi~Lin, Zhuohan Li, Dacheng Li, Eric~P. Xing, Hao Zhang, Joseph~E.
  Gonzalez, and Ion Stoica.
\newblock Judging {LLM}-as-a-judge with {MT-Bench} and {Chatbot Arena}.
\newblock In \emph{Advances in Neural Information Processing Systems
  (NeurIPS)}, 2023.

\bibitem[Zhang et~al.(2025{\natexlab{a}})Zhang, Li, Long, Zhang, Lin, Yang,
  Xie, Yang, Liu, Lin, Huang, and Zhou]{zhang2025qwen3emb}
Yanzhao Zhang, Mingxin Li, Dingkun Long, Xin Zhang, Huan Lin, Baosong Yang,
  Pengjun Xie, An~Yang, Dayiheng Liu, Junyang Lin, Fei Huang, and Jingren Zhou.
\newblock {Qwen3} embedding: Advancing text embedding and reranking through
  foundation models.
\newblock \emph{arXiv preprint arXiv:2506.05176}, 2025{\natexlab{a}}.

\bibitem[Chen et~al.(2024{\natexlab{b}})Chen, Jiang, Lin, Kwok, and
  Zhang]{chen2024routerdc}
Shuhao Chen, Weisen Jiang, Baijiong Lin, James~T. Kwok, and Yu~Zhang.
\newblock {RouterDC}: Query-based router by dual contrastive learning for
  assembling large language models.
\newblock In \emph{Advances in Neural Information Processing Systems
  (NeurIPS)}, 2024{\natexlab{b}}.

\bibitem[Varshney et~al.(2026)Varshney, Surla, Xu, Krishnan, Jeblick, Austin,
  Vaidya, and Onofrio]{varshney2026prefill}
Tanay Varshney, Annie~Prasanna Surla, Michelle Xu, Gomathy~Venkata Krishnan,
  Maximilian Jeblick, David Austin, Neal Vaidya, and Davide Onofrio.
\newblock {LLM} router: Rethinking routing with prefill activations.
\newblock \emph{arXiv preprint arXiv:2603.20895}, 2026.

\bibitem[Torti et~al.(2026)Torti, Rimoldi, Galanti, Poggio, and
  Beneventano]{torti2026geometry}
Leonardo Torti, Emanuele Rimoldi, Tomer Galanti, Tomaso Poggio, and
  Pierfrancesco Beneventano.
\newblock Embedding geometry shapes {LLM} routing: Tracing failure modes and
  improving generalization.
\newblock \emph{arXiv preprint arXiv:2610.19198}, 2026.

\bibitem[Wang et~al.(2026)Wang, White, Allahyar, Atreja, Zaratiana, and
  Zhang]{wang2026misguided}
Sam Wang, Julia White, Sahibzada Allahyar, Dhruv Atreja, Urchade Zaratiana, and
  Kelton Zhang.
\newblock Dynamic {LLM} routers are often misguided.
\newblock \emph{arXiv preprint arXiv:2610.02762}, 2026.

\bibitem[Li et~al.(2026)Li, Zhang, Guo, Wang, Tang, Zhang, Chen, Qi, Ye, Bai,
  Wang, and Hu]{li2026llmrouterbench}
Hao Li, Yiqun Zhang, Zhaoyan Guo, Chenxu Wang, Shengji Tang, Qiaosheng Zhang,
  Yang Chen, Biqing Qi, Peng Ye, Lei Bai, Zhen Wang, and Shuyue Hu.
\newblock {LLMRouterBench}: A massive benchmark and unified framework for {LLM}
  routing.
\newblock In \emph{Findings of the Association for Computational Linguistics
  (ACL)}, 2026.

\bibitem[Lu et~al.(2026)Lu, Zhang, Zhang, Yu, Wang, Chen, and
  Xing]{lu2026plateau}
Yifan Lu, Qiyue Zhang, Shenrun Zhang, Zhibo Yu, Zhuang Wang, Hanjie Chen, and
  Jiarong Xing.
\newblock The routing plateau: Understanding and breaking the accuracy limits
  of {LLM} routers.
\newblock \emph{arXiv preprint arXiv:2606.07587}, 2026.

\bibitem[Li and Zhou(2025)]{li2025moee}
Ziyue Li and Tianyi Zhou.
\newblock Your mixture-of-experts {LLM} is secretly an embedding model for
  free.
\newblock In \emph{International Conference on Learning Representations
  (ICLR)}, 2025.

\bibitem[Muennighoff et~al.(2025)Muennighoff, Soldaini, Groeneveld, Lo,
  Morrison, Min, Shi, Walsh, Tafjord, Lambert, Gu, Arora, Bhagia, Schwenk,
  Wadden, Wettig, Hui, Dettmers, Kiela, Farhadi, Smith, Koh, Singh, and
  Hajishirzi]{muennighoff2025olmoe}
Niklas Muennighoff, Luca Soldaini, Dirk Groeneveld, Kyle Lo, Jacob Morrison,
  Sewon Min, Weijia Shi, Evan~Pete Walsh, Oyvind Tafjord, Nathan Lambert,
  Yuling Gu, Shane Arora, Akshita Bhagia, Dustin Schwenk, David Wadden,
  Alexander Wettig, Binyuan Hui, Tim Dettmers, Douwe Kiela, Ali Farhadi,
  Noah~A. Smith, Pang~Wei Koh, Amanpreet Singh, and Hannaneh Hajishirzi.
\newblock {OLMoE}: Open mixture-of-experts language models.
\newblock In \emph{International Conference on Learning Representations
  (ICLR)}, 2025.

\bibitem[Olson et~al.(2025)Olson, Ratzlaff, Hinck, Luo, Yu, Xue, and
  Lal]{olson2025probing}
Matthew~Lyle Olson, Neale Ratzlaff, Musashi Hinck, Man Luo, Sungduk Yu, Chendi
  Xue, and Vasudev Lal.
\newblock Probing semantic routing in large mixture-of-expert models.
\newblock In \emph{Findings of the Association for Computational Linguistics:
  EMNLP}, 2025.

\bibitem[Feng et~al.(2025)Feng, Shen, and You]{feng2025graphrouter}
Tao Feng, Yanzhen Shen, and Jiaxuan You.
\newblock {GraphRouter}: A graph-based router for {LLM} selections.
\newblock In \emph{International Conference on Learning Representations
  (ICLR)}, 2025.

\bibitem[Jitkrittum et~al.(2026)Jitkrittum, Narasimhan, Rawat, Juneja, Wang,
  Wang, Go, Lee, Shenoy, Panigrahy, Menon, and Kumar]{jitkrittum2026uniroute}
Wittawat Jitkrittum, Harikrishna Narasimhan, Ankit~Singh Rawat, Jeevesh Juneja,
  Congchao Wang, Zifeng Wang, Alec Go, Chen-Yu Lee, Pradeep Shenoy, Rina
  Panigrahy, Aditya~Krishna Menon, and Sanjiv Kumar.
\newblock {UniRoute}: Universal model routing for efficient {LLM} inference.
\newblock In \emph{International Conference on Learning Representations
  (ICLR)}, 2026.

\bibitem[Shazeer et~al.(2017)Shazeer, Mirhoseini, Maziarz, Davis, Le, Hinton,
  and Dean]{shazeer2017outrageously}
Noam Shazeer, Azalia Mirhoseini, Krzysztof Maziarz, Andy Davis, Quoc Le,
  Geoffrey Hinton, and Jeff Dean.
\newblock Outrageously large neural networks: The sparsely-gated
  mixture-of-experts layer.
\newblock In \emph{International Conference on Learning Representations
  (ICLR)}, 2017.

\bibitem[{Qwen Team}(2025)]{yang2025qwen3}
{Qwen Team}.
\newblock {Qwen3} technical report.
\newblock \emph{arXiv preprint arXiv:2505.09388}, 2025.

\bibitem[{Qwen Team}(2026)]{qwen2026qwen36}
{Qwen Team}.
\newblock {Qwen3.6-35B-A3B}: Agentic coding power, now open to all.
\newblock Qwen Official Blog, \url{https://qwen.ai/blog?id=qwen3.6-35b-a3b},
  2026.

\bibitem[{DeepSeek-AI}(2024)]{deepseek2024v3}
{DeepSeek-AI}.
\newblock {DeepSeek-V3} technical report.
\newblock \emph{arXiv preprint arXiv:2412.19437}, 2024.

\bibitem[Liu et~al.(2025)Liu, Su, Yao, Jiang, Lai, Du, Qin, Xu, Lu, Yan, Chen,
  Zheng, Liu, Liu, Yin, He, Zhu, Wang, Wang, Dong, Zhang, Kang, Zhang, Xu,
  Zhang, Wu, Zhou, and Yang]{liu2025moonlight}
Jingyuan Liu, Jianlin Su, Xingcheng Yao, Zhejun Jiang, Guokun Lai, Yulun Du,
  Yidao Qin, Weixin Xu, Enzhe Lu, Junjie Yan, Yanru Chen, Huabin Zheng, Yibo
  Liu, Shaowei Liu, Bohong Yin, Weiran He, Han Zhu, Yuzhi Wang, Jianzhou Wang,
  Mengnan Dong, Zheng Zhang, Yongsheng Kang, Hao Zhang, Xinran Xu, Yutao Zhang,
  Yuxin Wu, Xinyu Zhou, and Zhilin Yang.
\newblock Muon is scalable for {LLM} training.
\newblock \emph{arXiv preprint arXiv:2502.16982}, 2025.

\bibitem[{Gemma Team}(2026)]{gemma2026gemma4}
{Gemma Team}.
\newblock {Gemma 4} technical report.
\newblock \emph{arXiv preprint arXiv:2607.02770}, 2026.

\bibitem[Feng et~al.(2026)Feng, Yu, Zhang, Dai, Yuan, Lei, Zhang, Zhu, Yue,
  Xuan, Liu, and You]{feng2026llmrouter}
Tao Feng, Fangxu Yu, Haozhen Zhang, Zhongjie Dai, Liangqi Yuan, Zijie Lei,
  Weizhi Zhang, Kunlun Zhu, Haodong Yue, Keyang Xuan, Ge~Liu, and Jiaxuan You.
\newblock {LLMRouter}: Unified infrastructure for developing, evaluating, and
  deploying {LLM} routers.
\newblock \emph{arXiv preprint arXiv:2608.06867}, 2026.

\bibitem[Somerstep et~al.(2025)Somerstep, Polo, de~Oliveira, Mangal, Silva,
  Bhardwaj, Yurochkin, and Maity]{somerstep2025carrot}
Seamus Somerstep, Felipe~Maia Polo, Allysson Flavio~Melo de~Oliveira, Prattyush
  Mangal, M{\'i}rian Silva, Onkar Bhardwaj, Mikhail Yurochkin, and Subha Maity.
\newblock {CARROT}: A cost aware rate optimal router.
\newblock \emph{arXiv preprint arXiv:2502.03261}, 2025.

\bibitem[van~den Berg et~al.(2006)van~den Berg, Hoefsloot, Westerhuis, Smilde,
  and van~der Werf]{vandenberg2006centering}
Robert~A. van~den Berg, Huub C.~J. Hoefsloot, Johan~A. Westerhuis, Age~K.
  Smilde, and Mari{\"e}t~J. van~der Werf.
\newblock Centering, scaling, and transformations: improving the biological
  information content of metabolomics data.
\newblock \emph{BMC Genomics}, 7:\penalty0 142, 2006.
\newblock \doi{10.1186/1471-2164-7-142}.

\bibitem[Nadaraya(1964)]{nadaraya1964estimating}
E.~A. Nadaraya.
\newblock On estimating regression.
\newblock \emph{Theory of Probability and Its Applications}, 9\penalty0
  (1):\penalty0 141--142, 1964.
\newblock \doi{10.1137/1109020}.

\bibitem[Watson(1964)]{watson1964smooth}
Geoffrey~S. Watson.
\newblock Smooth regression analysis.
\newblock \emph{Sankhy\={a}: The Indian Journal of Statistics, Series A},
  26\penalty0 (4):\penalty0 359--372, 1964.
\newblock URL \url{https://www.jstor.org/stable/25049340}.

\bibitem[Lai et~al.(2026)Lai, Chen, and Ye]{lai2026equirouter}
Guannan Lai, Long Chen, and Han-Jia Ye.
\newblock When {LLM} routers overpay: The cost of strong-model preference.
\newblock In \emph{Advances in Neural Information Processing Systems
  (NeurIPS)}, 2026.

\bibitem[Aggarwal et~al.(2024)Aggarwal, Madaan, Anand, Potharaju, Mishra, Zhou,
  Gupta, Rajagopal, Kappaganthu, Yang, Upadhyay, Faruqui, and
  Mausam]{aggarwal2024automix}
Pranjal Aggarwal, Aman Madaan, Ankit Anand, Srividya~Pranavi Potharaju, Swaroop
  Mishra, Pei Zhou, Aditya Gupta, Dheeraj Rajagopal, Karthik Kappaganthu,
  Yiming Yang, Shyam Upadhyay, Manaal Faruqui, and Mausam.
\newblock {AutoMix}: Automatically mixing language models.
\newblock In \emph{Advances in Neural Information Processing Systems
  (NeurIPS)}, 2024.

\bibitem[Fonseca et~al.(2026)Fonseca, Rodrigues, and
  Romano]{fonseca2026innerexpert}
Jo{\~a}o Fonseca, Rodrigo Rodrigues, and Paolo Romano.
\newblock Mixture-of-expert blocks contain strong hallucination detection
  signals.
\newblock \emph{arXiv preprint arXiv:2608.17687}, 2026.

\bibitem[Du et~al.(2026)Du, Rossi, and Hu]{du2026routeverify}
Yucheng Du, Ryan~A. Rossi, and Xiyang Hu.
\newblock {RouteVerify}: Routing interventions for step-level verification in
  mixture-of-experts models.
\newblock \emph{arXiv preprint arXiv:2611.25780}, 2026.

\bibitem[Pandhare and Bharucha(2026)]{pandhare2026scoutroute}
Rajdeep Pandhare and Delzaan Bharucha.
\newblock {ScoutRoute}: Efficient mixture-of-experts routing using internal
  language model signals.
\newblock \emph{arXiv preprint arXiv:2610.23443}, 2026.

\bibitem[Huang et~al.(2025)Huang, Shi, Zhu, Chen, and Quan]{huang2025lookahead}
Canbin Huang, Tianyuan Shi, Yuhua Zhu, Ruijun Chen, and Xiaojun Quan.
\newblock Lookahead routing for large language models.
\newblock In \emph{Advances in Neural Information Processing Systems
  (NeurIPS)}, 2025.

\bibitem[Zhuang et~al.(2025)Zhuang, Wu, Wen, Li, Jiao, and
  Ramchandran]{zhuang2025embedllm}
Richard Zhuang, Tianhao Wu, Zhaojin Wen, Andrew Li, Jiantao Jiao, and Kannan
  Ramchandran.
\newblock {EmbedLLM}: Learning compact representations of large language
  models.
\newblock In \emph{International Conference on Learning Representations
  (ICLR)}, 2025.

\bibitem[Song et~al.(2025)Song, Huang, Cheng, Gao, Xu, Zhao, Wang, and
  Wu]{song2025irtrouter}
Wei Song, Zhenya Huang, Cheng Cheng, Weibo Gao, Bihan Xu, Guanhao Zhao, Fei
  Wang, and Runze Wu.
\newblock {IRT-Router}: Effective and interpretable multi-{LLM} routing via
  item response theory.
\newblock In \emph{Proceedings of the 63rd Annual Meeting of the Association
  for Computational Linguistics (ACL)}, 2025.

\bibitem[Zhang et~al.(2025{\natexlab{b}})Zhang, Li, Chen, Zhang, Ye, Bai, and
  Hu]{zhang2025avengerspro}
Yiqun Zhang, Hao Li, Jianhao Chen, Hangfan Zhang, Peng Ye, Lei Bai, and Shuyue
  Hu.
\newblock Beyond {GPT-5}: Making {LLMs} cheaper and better via
  performance--efficiency optimized routing.
\newblock \emph{arXiv preprint arXiv:2508.12631}, 2025{\natexlab{b}}.

\bibitem[Tang et~al.(2026)Tang, Lin, Ye, Ye, Li, Zhang, Wang, Zhang, Hu, Chen,
  Bai, and Ouyang]{tang2026jisi}
Shengji Tang, Weihao Lin, Peng Ye, Jingqi Ye, Hao Li, Yiqun Zhang, Xiaosong
  Wang, Bo~Zhang, Shuyue Hu, Tao Chen, Lei Bai, and Wanli Ouyang.
\newblock Beyond {Gemini-3-Pro}: Revisiting {LLM} routing and aggregation at
  scale.
\newblock In \emph{International Conference on Machine Learning (ICML)}, 2026.

\bibitem[Jitkrittum et~al.(2023)Jitkrittum, Gupta, Menon, Narasimhan, Rawat,
  and Kumar]{jitkrittum2023confidence}
Wittawat Jitkrittum, Neha Gupta, Aditya~Krishna Menon, Harikrishna Narasimhan,
  Ankit~Singh Rawat, and Sanjiv Kumar.
\newblock When does confidence-based cascade deferral suffice?
\newblock In \emph{Advances in Neural Information Processing Systems
  (NeurIPS)}, 2023.

\bibitem[Zhang et~al.(2025{\natexlab{c}})Zhang, Mehradfar, Dimitriadis, and
  Avestimehr]{zhang2025uncertainty}
Tuo Zhang, Asal Mehradfar, Dimitrios Dimitriadis, and Salman Avestimehr.
\newblock Leveraging uncertainty estimation for efficient {LLM} routing.
\newblock \emph{arXiv preprint arXiv:2502.11021}, 2025{\natexlab{c}}.

\bibitem[Zheng et~al.(2025)Zheng, Chen, Zhang, Kundu, Li, Liu, Xing, Wang, and
  Yao]{zheng2025citer}
Wenhao Zheng, Yixiao Chen, Weitong Zhang, Souvik Kundu, Yun Li, Zhengzhong Liu,
  Eric~P. Xing, Hongyi Wang, and Huaxiu Yao.
\newblock {CITER}: Collaborative inference for efficient large language model
  decoding with token-level routing.
\newblock \emph{arXiv preprint arXiv:2502.01976}, 2025.

\bibitem[Xue et~al.(2024)Xue, Zheng, Fu, Ni, Zheng, Zhou, and
  You]{xue2024openmoe}
Fuzhao Xue, Zian Zheng, Yao Fu, Jinjie Ni, Zangwei Zheng, Wangchunshu Zhou, and
  Yang You.
\newblock {OpenMoE}: An early effort on open mixture-of-experts language
  models.
\newblock In \emph{International Conference on Machine Learning (ICML)}, 2024.

\bibitem[Lo et~al.(2025)Lo, Huang, Qiu, Wang, and Fu]{lo2025closer}
Ka~Man Lo, Zeyu Huang, Zihan Qiu, Zili Wang, and Jie Fu.
\newblock A closer look into mixture-of-experts in large language models.
\newblock In \emph{Findings of the Association for Computational Linguistics:
  NAACL}, 2025.

\bibitem[Fedus et~al.(2022)Fedus, Zoph, and Shazeer]{fedus2022switch}
William Fedus, Barret Zoph, and Noam Shazeer.
\newblock Switch transformers: Scaling to trillion parameter models with simple
  and efficient sparsity.
\newblock \emph{Journal of Machine Learning Research}, 23\penalty0
  (120):\penalty0 1--39, 2022.

\bibitem[Jiang et~al.(2024)Jiang, Sablayrolles, Roux, Mensch, Savary, Bamford,
  Chaplot, de~las Casas, Hanna, Bressand, Lengyel, Bour, Lample, Lavaud,
  Saulnier, Lachaux, Stock, Subramanian, Yang, Antoniak, Scao, Gervet, Lavril,
  Wang, Lacroix, and El~Sayed]{jiang2024mixtral}
Albert~Q. Jiang, Alexandre Sablayrolles, Antoine Roux, Arthur Mensch, Blanche
  Savary, Chris Bamford, Devendra~Singh Chaplot, Diego de~las Casas, Emma~Bou
  Hanna, Florian Bressand, Gianna Lengyel, Guillaume Bour, Guillaume Lample,
  L{\'e}lio~Renard Lavaud, Lucile Saulnier, Marie-Anne Lachaux, Pierre Stock,
  Sandeep Subramanian, Sophia Yang, Szymon Antoniak, Teven~Le Scao,
  Th{\'e}ophile Gervet, Thibaut Lavril, Thomas Wang, Timoth{\'e}e Lacroix, and
  William El~Sayed.
\newblock Mixtral of experts.
\newblock \emph{arXiv preprint arXiv:2401.04088}, 2024.

\bibitem[Chen et~al.(2022)Chen, Deng, Wu, Gu, and Li]{chen2022towards}
Zixiang Chen, Yihe Deng, Yue Wu, Quanquan Gu, and Yuanzhi Li.
\newblock Towards understanding the mixture-of-experts layer in deep learning.
\newblock In \emph{Advances in Neural Information Processing Systems
  (NeurIPS)}, 2022.

\bibitem[Tian et~al.(2023)Tian, Mitchell, Zhou, Sharma, Rafailov, Yao, Finn,
  and Manning]{tian2023just}
Katherine Tian, Eric Mitchell, Allan Zhou, Archit Sharma, Rafael Rafailov,
  Huaxiu Yao, Chelsea Finn, and Christopher~D. Manning.
\newblock Just ask for calibration: Strategies for eliciting calibrated
  confidence scores from language models fine-tuned with human feedback.
\newblock In \emph{Proceedings of the 2023 Conference on Empirical Methods in
  Natural Language Processing (EMNLP)}, 2023.

\bibitem[Xiong et~al.(2024)Xiong, Hu, Lu, Li, Fu, He, and Hooi]{xiong2024can}
Miao Xiong, Zhiyuan Hu, Xinyang Lu, Yifei Li, Jie Fu, Junxian He, and Bryan
  Hooi.
\newblock Can {LLMs} express their uncertainty? an empirical evaluation of
  confidence elicitation in {LLMs}.
\newblock In \emph{International Conference on Learning Representations
  (ICLR)}, 2024.

\bibitem[Bradley and Terry(1952)]{bradley1952rank}
Ralph~Allan Bradley and Milton~E. Terry.
\newblock Rank analysis of incomplete block designs: {I}. the method of paired
  comparisons.
\newblock \emph{Biometrika}, 39\penalty0 (3/4):\penalty0 324--345, 1952.

\bibitem[{Llama Team, AI @ Meta}(2024)]{grattafiori2024llama3}
{Llama Team, AI @ Meta}.
\newblock The {Llama 3} herd of models.
\newblock \emph{arXiv preprint arXiv:2407.21783}, 2024.

\bibitem[{Gemma Team}(2025)]{gemma2025gemma3}
{Gemma Team}.
\newblock {Gemma 3} technical report.
\newblock \emph{arXiv preprint arXiv:2503.19786}, 2025.

\bibitem[Cobbe et~al.(2021)Cobbe, Kosaraju, Bavarian, et~al.]{cobbe2021gsm8k}
Karl Cobbe, Vineet Kosaraju, Mohammad Bavarian, et~al.
\newblock Training verifiers to solve math word problems.
\newblock \emph{arXiv preprint arXiv:2110.14168}, 2021.

\bibitem[Hendrycks et~al.(2021{\natexlab{a}})Hendrycks, Burns, Kadavath,
  et~al.]{hendrycks2021math}
Dan Hendrycks, Collin Burns, Saurav Kadavath, et~al.
\newblock Measuring mathematical problem solving with the {MATH} dataset.
\newblock In \emph{NeurIPS Datasets and Benchmarks Track}, 2021{\natexlab{a}}.

\bibitem[Austin et~al.(2021)Austin, Odena, Nye, et~al.]{austin2021mbpp}
Jacob Austin, Augustus Odena, Maxwell Nye, et~al.
\newblock Program synthesis with large language models.
\newblock \emph{arXiv preprint arXiv:2108.07732}, 2021.

\bibitem[Chen et~al.(2021)Chen, Tworek, Jun, et~al.]{chen2021humaneval}
Mark Chen, Jerry Tworek, Heewoo Jun, et~al.
\newblock Evaluating large language models trained on code.
\newblock \emph{arXiv preprint arXiv:2107.03374}, 2021.

\bibitem[Hendrycks et~al.(2021{\natexlab{b}})Hendrycks, Burns, Basart,
  et~al.]{hendrycks2021mmlu}
Dan Hendrycks, Collin Burns, Steven Basart, et~al.
\newblock Measuring massive multitask language understanding.
\newblock In \emph{International Conference on Learning Representations
  (ICLR)}, 2021{\natexlab{b}}.

\bibitem[Clark et~al.(2018)Clark, Cowhey, Etzioni, et~al.]{clark2018arc}
Peter Clark, Isaac Cowhey, Oren Etzioni, et~al.
\newblock Think you have solved question answering? try {ARC}, the {AI2}
  reasoning challenge.
\newblock \emph{arXiv preprint arXiv:1803.05457}, 2018.

\bibitem[Huang et~al.(2023)Huang, Bai, Zhu, et~al.]{huang2023ceval}
Yuzhen Huang, Yuzhuo Bai, Zhihao Zhu, et~al.
\newblock {C-Eval}: A multi-level multi-discipline chinese evaluation suite for
  foundation models.
\newblock In \emph{Advances in Neural Information Processing Systems
  (NeurIPS)}, 2023.

\end{thebibliography}

\clearpage
\appendix

\section{Related Work}
\label{sec:related}

Table~\ref{tab:app-related} positions \textsc{MoER} against prior LLM routing, verification, and MoE-probing paradigms by decision-time input, answer-verification mechanism, style debiasing, and new-model onboarding requirements.

\begin{table*}[t]
\centering
\scriptsize
\setlength{\tabcolsep}{3.2pt}
\caption{\textbf{Positioning \textsc{MoER} against existing LLM routing, verification, and MoE-probing paradigms.} Comparison across decision-time signals, zero-embedding operation, target actions, style debiasing, and unseen-model onboarding.}
\label{tab:app-related}
\vspace{2pt}
\resizebox{\textwidth}{!}{%
\begin{tabular}{llcccc}
\toprule
\textbf{Paradigm \& Representative Works} & \textbf{Decision-Time Input / Signal} & \textbf{0-Emb} & \textbf{Target \& Action} & \textbf{Style Debias} & \textbf{Unseen New LLM} \\
\midrule
Predictive Routers \citep{ding2024hybridllm,chen2024routerdc,ong2025routellm,zhuang2025embedllm,feng2025graphrouter,song2025irtrouter,somerstep2025carrot,zhang2025avengerspro,tang2026jisi,jitkrittum2026uniroute,lai2026equirouter} & Prompt text embeddings + head & $\times$ & External choice (query only) & $\times$ & Labeled probes\textsuperscript{$\dagger$} \\
Model Cascades \citep{chen2023frugalgpt,jitkrittum2023confidence,gupta2024cascades,aggarwal2024automix,zhang2025uncertainty,dekoninck2025unified} & Cheap-model logits / resp.\ emb. & $\times$ & External stop / escalate & $\times$ & $\times$ \\
Latent Lookahead \citep{huang2025lookahead} & Predicted latent response (1 pass) & $\checkmark$ & External choice (pre-gen.) & $\times$ & Trained latent head \\
Pairwise Cross-Encoders \citep{jiang2023llmblender} & Joint encoder over answer pairs & $\checkmark$ & External rerank (decode-free) & $\times$ & Scores supplied ans. \\
Generative Judges \citep{zheng2023judging,zheng2025citer} & Autoregressive judge decoding & $\checkmark$ & External critique / select (slow) & $\times$ & Scores supplied ans. \\
Dense Prefill / Logit Routers \citep{varshney2026prefill,pandhare2026scoutroute} & Dense states $h^{(\ell)}$ / logits (2048--2816d) & $\checkmark$ & External choice (query only) & $\times$ & $\times$ \\
MoE Embedding \& Intra-Model Probes \citep{xue2024openmoe,lo2025closer,olson2025probing,li2025moee,fonseca2026innerexpert,du2026routeverify} & Intra-model routing / router logits & $\checkmark$ & Text emb.\ / self halluc.\ \& step check & $\times$ & -- \\
\midrule
\rowcolor{moetintteal}
\textbf{\textsc{MoER} (Ours: Plug-In \& Standalone)} & \textbf{Frozen sparse \texttt{mlp.gate} (128--256d/L)} & $\checkmark$\textsuperscript{*} & \textbf{External select + 1-prefill verify} & $\checkmark$ (Eq.~\ref{eq:style-debias}) & \textbf{Unlabeled probes + peers}\textsuperscript{$\ddagger$} \\
\bottomrule
\end{tabular}%
}
\vspace{1pt}
\raggedright{\scriptsize\textsuperscript{*}Zero external text embeddings in the plug-in replacement and Standalone Cascade; only the test-time LOMO query head retains \texttt{Emb-4B} query embeddings. \textsuperscript{$\dagger$}UniRoute onboards unseen models using labeled error profiles on representative prompts. \textsuperscript{$\ddagger$}\textsc{MoER} LOMO requires zero target grades for the newcomer, using unlabeled newcomer probe outputs and graded seen peers.}
\end{table*}

\subsection{LLM Routing}
Dynamic LLM routing coordinates heterogeneous candidate pools across three classes distinguished by decision-time signals \citep{hu2024routerbench,jiangeng2026systematic,moslem2026survey}:
\begin{itemize}[leftmargin=1.1em,itemsep=2pt,topsep=2pt]
\item \textbf{Query-only predictive routers:} Score candidates prior to generation from prompt embeddings via preference factorization, contrastive learning, graph networks, item-response models, cluster maps, or cost-aware bilinear ranking \citep{ding2024hybridllm,chen2024routerdc,ong2025routellm,zhuang2025embedllm,feng2025graphrouter,song2025irtrouter,somerstep2025carrot,zhang2025avengerspro,tang2026jisi,jitkrittum2026uniroute,lai2026equirouter}.
\item \textbf{Model cascades:} Invoke a cheaper model first and escalate using confidence, token uncertainty, POMDP meta-verification, or unified routing--cascading objectives \citep{chen2023frugalgpt,jitkrittum2023confidence,gupta2024cascades,aggarwal2024automix,zhang2025uncertainty,dekoninck2025unified}.
\item \textbf{Collaborative, lookahead, and generative routers:} Predict latent response representations in one forward pass before generation \citep{huang2025lookahead}, or inspect generated answers via pairwise rankers, generative judges, or token-level routing \citep{jiang2023llmblender,zheng2023judging,zheng2025citer}.
\item \textbf{Observed bottlenecks:} Recent empirical audits expose narrow accuracy plateaus, OOD degradation, and topic-dominated embedding artifacts in query-only routers \citep{li2026llmrouterbench,lu2026plateau,torti2026geometry,wang2026misguided}---motivations that \textsc{MoER} addresses via frozen sparse MoE routing patterns.
\end{itemize}

\subsection{Mechanisms under Mixture-of-Experts}
Sparsely-gated MoE LLMs decouple total parameter capacity from active compute by dispatching each token to a small subset of FFN experts \citep{shazeer2017outrageously,fedus2022switch,jiang2024mixtral,deepseek2024v3,muennighoff2025olmoe,liu2025moonlight,yang2025qwen3}:
\begin{itemize}[leftmargin=1.1em,itemsep=2pt,topsep=2pt]
\item \textbf{Theory and layer dynamics:} \citet{chen2022towards} analyze how MoE gating partitions latent cluster structure; \citet{xue2024openmoe} document context-independent shallow routing and early lock-in; \citet{lo2025closer} observe deepening functional diversity across layers with final-layer distributional outliers.
\item \textbf{Router probing vs.\ external routing:} Probing studies reveal semantic specialization in router weights \citep{olson2025probing}, extract them as training-free text embeddings \citep{li2025moee}, and read intra-model MoE routing states to detect hallucinations (\textsc{InnerExpert} \citep{fonseca2026innerexpert}) or verify reasoning steps (\textsc{RouteVerify} \citep{du2026routeverify}). \textsc{MoER} instead repurposes frozen MoE routing patterns for \emph{external} black-box LLM selection, style-debiased answer verification, and costed 3-hop escalation across four benchmarks.
\end{itemize}

\subsection{Verification and Internal Probing}
Post-generation verification and internal-state routing span four families with distinct decision-time inputs and latency trade-offs:
\begin{itemize}[leftmargin=1.1em,itemsep=2pt,topsep=2pt]
\item \textbf{Pairwise cross-encoders:} Learned encoder rankers such as PairRM in LLM-Blender \citep{jiang2023llmblender} score completed answer pairs in a single forward pass without autoregressive judge decoding, though they train dedicated ranker backbones over full text rather than reusing frozen MoE routing patterns.
\item \textbf{Generative judges and confidence verbalization:} LLM-as-a-Judge models \citep{zheng2023judging} decode free-form critiques and verdicts, suffering multi-token decoding latency, truncation failures, and order sensitivity; verbalized confidence degrades under distribution shift \citep{tian2023just,xiong2024can}.
\item \textbf{White-box dense prefill and logit routers:} \citet{varshney2026prefill} and \citet{pandhare2026scoutroute} probe prompt-side dense residual hidden states or logits from a local model to predict external model competence prior to generation.
\item \textbf{Sparse routing verification (\textsc{MoER}):} Our standalone verifier reads native sparse FFN routing distributions (\texttt{mlp.gate}) over deep answer body and conclusion tokens in one decode-free prefill pass per frozen MoE backbone---avoiding wide dense-state extraction, autoregressive judge decoding, and hyperparameter tuning. An optional high-budget dual-order \texttt{1-vs-1} extension (Appendix~\ref{app:exp}) applies swap-antisymmetric scoring \citep{bradley1952rank}.
\end{itemize}

\section{Implementation Details and Workloads}
\label{app:impl}

\subsection{Benchmarks, Candidate Pools, Grade Rules, and Fold Hygiene}

Table~\ref{tab:app-benchmarks} specifies all four evaluation benchmarks, exact candidate pools, split protocols, and cost metrics.

\begin{table*}[t]
\centering
\scriptsize
\setlength{\tabcolsep}{3.5pt}
\renewcommand{\arraystretch}{1.08}
\caption{\textbf{Benchmark specifications, candidate pools, split protocols, and cost metrics.} All four benchmarks provide full $M$-model coverage; the 45,638-query Prefix-4 union spans OpenSpec-940, full RouterBench (5 non-GPT-4 models), and xRouteBench.}
\label{tab:app-benchmarks}
\vspace{2pt}
\resizebox{\textwidth}{!}{%
\begin{tabular}{lc>{\raggedright\arraybackslash}p{6.0cm}>{\raggedright\arraybackslash}p{3.9cm}>{\raggedright\arraybackslash}p{2.7cm}}
\toprule
\textbf{Benchmark} & \textbf{Queries (Main / Pref.-4)} & \textbf{Complete Candidate Pool ($M$ models)} & \textbf{ID \& OOD Split Protocol} & \textbf{Cost Metric} \\
\midrule
\textbf{OpenSpec-940} & 940 / 940 & 5: \texttt{Llama-3.1-8B} \citep{grattafiori2024llama3}, \texttt{Mistral-Nemo-12B}, \texttt{Gemma-3-27B} \citep{gemma2025gemma3}, non-think \texttt{GLM-4.7-Flash}, \texttt{LFM2-24B-A2B} & ID: stratified 5-fold CV;\newline OOD: 5-domain LODO (188/dom.) & Active FLOPs\newline $P_m^{\text{act}}(n_{\text{out}}{+}0.25\,n_{\text{in}})$ \\
\textbf{RouterBench} & 2,000 / 36,481 & 6 (first 5 in Pref.-4): \texttt{claude-v2}, \texttt{gpt-3.5-turbo-1106}, \texttt{Yi-34B-Chat}, \texttt{mixtral-8x7b-chat}, \texttt{code-llama-instruct-34b}, \texttt{gpt-4-1106-preview} & ID: 5-fold CV (5,472 test in Pref.-4);\newline OOD: 8-family LODO & Provider USD \\
\textbf{xRouteBench} & 8,217 / 8,217 & 6: \texttt{cogito-v2-1-671b}, \texttt{llama-3.3-70b-instruct-turbo}, \texttt{deepseek-v3.1}, \texttt{mistral-small-3-24b-instruct}, \texttt{gemma-2-9b-it}, \texttt{llama-3-8b-instruct-lite} & ID: 3,729 official test;\newline OOD: 13-task LODO & Provider USD \\
\textbf{SPROUT-Hard} & 3,451 / -- & 6: \texttt{openai-gpt-4o}, \texttt{aws-claude-3-5-sonnet-v1}, \texttt{wxai-llama-3-3-70b-instruct}, \texttt{openai-gpt-4o-mini}, \texttt{wxai-granite-3-8b-instruct}, \texttt{wxai-mixtral-8x7b-instruct} & ID: stratified 5-fold CV\newline (4 hard datasets) & Provider USD \\
\bottomrule
\end{tabular}%
}
\end{table*}

\begin{itemize}[leftmargin=1.1em,itemsep=2pt,topsep=2pt]
\item \textbf{OpenSpec-940 construction and grading:} Built with seed 42 across 5 equal domains (200 tasks each; 60 tasks---12 per domain---are reserved as a separate pilot probe and excluded from evaluation, leaving $N{=}940$, 188 per domain): \texttt{Math} (100 GSM8K \citep{cobbe2021gsm8k} + 100 MATH-500 \citep{hendrycks2021math}, symbolic math verifier), \texttt{Code} (100 MBPP \citep{austin2021mbpp} + 100 HumanEval \citep{chen2021humaneval}, unit-test execution verifier), \texttt{Science} (152 MMLU \citep{hendrycks2021mmlu} STEM/medicine + 48 ARC-Challenge \citep{clark2018arc}, exact multiple-choice verifier), \texttt{Chinese} (200 C-Eval \citep{huang2023ceval} across 17 subjects, exact multiple-choice verifier), and \texttt{Logic/Constraint} (100 deterministic logic puzzles + 100 programmatic constraint-following tasks). All 1,000 reference answers pass verification and 3,000 negative controls yield 0 passes; grades are strictly binary $\{0,1\}$. OpenSpec-940 reuses only publicly released evaluation splits under their upstream open licenses and distributes a reproducibility manifest rather than redistributing restricted third-party test items.
\item \textbf{RouterBench-2K sampling and SPROUT-Hard subset:} The 2,000-query RouterBench subset draws a family-balanced sample from the 36,481-query release (all 80 MT-Bench queries plus 274--275 queries from each of ARC-Challenge, GSM8K, HellaSwag, MBPP, MMLU, OpenAI Evals, and WinoGrande) aligned 1-to-1 with the 6-model order in Table~\ref{tab:app-benchmarks}; Prefix-4 evaluates the first 5 non-GPT-4 models on all 36,481 queries. SPROUT-Hard retains the 3,451 queries from SPROUT's four hard reasoning subsets (MMLU-Pro, GPQA-Extended, MuSR, and MATH; no separate LODO split is defined across these four heterogeneous datasets).
\item \textbf{Fractional grades and $r{=}0.5$ threshold alignment:} Across all 86,708 evaluated $(x_i, m)$ entries, OpenSpec-940 has 0 fractional grades; RouterBench-2K has 2,041 fractional grades (310 equal to $0.5$, 2.58\%); xRouteBench has 2,512 fractional grades (52 equal to $0.5$, 0.11\%); and SPROUT-Hard has 697 fractional grades (6 equal to $0.5$, 0.03\%). All routing metrics (AIQ, Score@BS, Sav95\%, and prospective selected score) evaluate exact continuous mean grades $100\,\mathbb{E}[r]$. Training-fold positive centroids ($\mathcal{C}_i = \{m : r_{i,m} > 0.5\}$) use strict $r > 0.5$ to exclude exact half-credit ties from the plug-in success prototype, whereas binary AUROC diagnostics use the standard $r \ge 0.5$ split.
\item \textbf{Zero held-out leakage \& fold-internal fitting:} Query-grouped folds prevent responses to the same query identifier from crossing train and test partitions; all training means, IDF weights, ZCA matrices, kernel weights, SVD bases, CKA weights, prototypes, calibrators, and ex-ante verification costs $\hat{v}_m$ are fit strictly inside training folds. Plug-in disagreement weights $1 + 3\,\mathrm{var}(r_i)/\overline{\mathrm{var}}_{\text{tr}}$ normalize $\overline{\mathrm{var}}_{\text{tr}}$ strictly inside each training fold.
\item \textbf{Figure~\ref{fig:obs1_obs3}c--f probing spans and normalization ablations:} In panels~c--d, \texttt{Query-MoE} averages untuned \texttt{Qwen3-30B-A3B} routing distributions across 50\%--100\% depth on prompt $S_0$ ($S_0{+}S_4$ raises 4-benchmark Top-5 / 15NN-AUC to $68.53 / 76.64$); \texttt{Resp-MoE} averages 55\%--90\% depth (128d, per-model mean-centered) over up to 1,024 answer tokens, versus 64-token prefixes for 2,560d \texttt{Resp Emb-4B}; \texttt{Rand} reports chance agreement on $\mathbf{1}[r \ge 0.5]$. In panel~e, across OpenSpec-940 / RouterBench / xRouteBench / SPROUT-Hard (chance $20.0\% / 16.7\% / 16.7\% / 16.7\%$), 5-fold ridge model-identity accuracy is $40.4\% / 45.0\% / 46.4\% / 54.6\%$ on raw probabilities $p$, $57.5\% / 53.7\% / 59.6\% / 73.2\%$ on uncentered $z = \sqrt{p}$, and rises to $62.9\% / 57.8\% / 63.1\% / 81.9\%$ under global Z-scoring, whereas per-model centering $z - \bar{z}_m$ reduces all four to chance ($20.1\% / 15.9\% / 17.1\% / 16.6\%$).
\item \textbf{Visual asset attribution:} Model and provider icons in Figures~\ref{fig:teaser}--\ref{fig:framework} are adapted from \texttt{@lobehub/icons} (MIT License) for illustrative identification only; all trademarks and logos remain the property of their respective owners.
\end{itemize}

\subsection{Timing Workloads, Step~1 $C_q$, and Cost Conversion}

Table~\ref{tab:app-workloads} documents measured query-side (Step~1) and answer-verification (Step~2 and dual-order) timings alongside billing rates:
\begin{itemize}[leftmargin=1.1em,itemsep=2pt,topsep=2pt]
\item \textbf{USD benchmarks (RouterBench, xRouteBench, SPROUT-Hard):} Batched ($B{=}16$, including readback; CPU kernel/NW head scoring is $<0.2$\,ms/query) throughput is billed at \$3.50/hr ($\approx\$9.72{\times}10^{-4}$/s): $10.3$\,ms/answer ($\$1.00{\times}10^{-5}$) for \texttt{Qwen3-30B-A3B} (Single-MoE), $21.1$\,ms/answer ($\$2.05{\times}10^{-5}$) for Multi-MoE (\texttt{Qwen3-30B-A3B} + \texttt{Gemma-4-26B-A4B}, billing both), and $6.0$\,ms/answer ($\$0.58{\times}10^{-5}$) for 64-token \texttt{Emb-4B}.
\item \textbf{Active-FLOPs benchmark (OpenSpec-940):} Realized verification FLOPs follow $P_{\text{MoE}}^{\text{act}} \times 0.25 \times (160 + \min(|y|, 1024))$ ($P_{\text{MoE}}^{\text{act}}{=}3.0$ nominal for Single-MoE \texttt{Qwen3-30B-A3B}, $7.0$ for Multi-MoE, $160$ mean prompt tokens); online escalation uses training-fold per-model means $\hat{v}_m$ while billing realized $v_m$.
\item \textbf{Query-side Step~1 overhead ($C_q$) and $C_{\text{end}}$:} On 64 real RouterBench prompts ($B{=}16$, end-to-end including tokenization and FP16 readback), Step~1 \texttt{Qwen3-30B-A3B} takes $15.3$\,ms ($k{=}0$ prefill, $\$1.49{\times}10^{-5}$), $25.3$\,ms ($k{=}4$, $\$2.46{\times}10^{-5}$), and $35.2$\,ms ($k{=}8$, $\$3.42{\times}10^{-5}$; $144$ active FLOP-units on OpenSpec-940, $2.4\%$ of Best-Single's $5{,}941$ units), compared with $9.8$\,ms ($\$0.95{\times}10^{-5}$) for \texttt{Emb-4B}. Primary Table~\ref{tab:cascade-macro} reports $C_{\text{ext+ver}}$ (excluding $C_q$); Appendix Tables~\ref{tab:app-prospective}--\ref{tab:app-cend} audit frozen prospective policies, end-to-end $C_{\text{end}} = C_{\text{ext+ver}} + C_q$, and matched-span controls.
\end{itemize}

\begin{table*}[t]
\centering
\footnotesize
\setlength{\tabcolsep}{6.0pt}
\caption{\textbf{Measured query-side (Step~1) and verification (Step~2 / pairwise) workloads.} Top: 64 RouterBench prompts billed at \$3.50/hr ($B{=}16$). Middle: batched Step~2 verifier rates on USD pools. Bottom: 32 OpenSpec-940 traces (greedy judges capped at 256 tokens).}
\label{tab:app-workloads}
\vspace{2pt}
\begin{tabular}{lcccc}
\toprule
\textbf{Checkpoint / Mode} & \textbf{Batch} & \textbf{Cap / Span} & \textbf{Time / Call} & \textbf{Billing / Role} \\
\midrule
\texttt{Emb-4B} Query ($S_0$) & 16 / 1 & Prompt & 9.8 / 22.5\,ms & $\$0.95{\times}10^{-5}$ ($C_q$) \\
\texttt{Qwen3-30B-A3B} Step~1 ($S_0$) & 16 / 1 & $k{=}0$ & 15.3 / 43.4\,ms & $\$1.49{\times}10^{-5}$ ($C_q$) \\
\texttt{Qwen3-30B-A3B} Step~1 ($S_0{+}S_4$) & 16 / 1 & $k{=}4$ & 25.3 / 184.1\,ms & $\$2.46{\times}10^{-5}$ ($C_q$) \\
\texttt{Qwen3-30B-A3B} Step~1 ($S_0{+}S_8$) & 16 / 1 & $k{=}8$ & 35.2 / 328.4\,ms & $\$3.42{\times}10^{-5}$ ($C_q$) \\
\midrule
\texttt{Emb-4B} Verifier (solo) & $B{=}16$ & 64 tok & 6.0\,ms & $\$0.58{\times}10^{-5}$ ($v_m$) \\
\texttt{Qwen3-30B-A3B} (Single-MoE solo) & $B{=}16$ & 1024 tok & 10.3\,ms & $\$1.00{\times}10^{-5}$ ($v_m$) \\
\texttt{Qwen3-30B} + \texttt{Gemma-4} (Multi-MoE solo) & $B{=}16$ & 1024 tok & 10.3+10.8\,ms & $\$2.05{\times}10^{-5}$ ($v_m$) \\
\midrule
\texttt{Qwen3.6} / \texttt{Gemma-4} (solo) & 16 & 1024 tok & 20.9 / 29.8\,ms & Fig.~\ref{fig:exp-lomo-controls}c \\
\texttt{Qwen3.6} / \texttt{Gemma-4} (solo) & 1 & 1024 tok & 99.6 / 68.4\,ms & Fig.~\ref{fig:exp-lomo-controls}c \\
\texttt{Qwen3.6} / \texttt{Gemma-4} (\texttt{1-vs-1} pair) & 1 & $2{\times}$pair & 299.5 / 231.9\,ms & Table~\ref{tab:app-controls} \\
\texttt{Qwen3.6} / \texttt{Gemma-4} (Judge pair) & 1 & 228/234 tok & 10.5 / 9.6\,s & Fig.~\ref{fig:exp-lomo-controls}c ($/2$) \\
\bottomrule
\end{tabular}
\end{table*}

\subsection{Multi-Hop Scaling, Plug-In Details, and Hyperparameters}
\label{app:plugin-details}

\begin{figure*}[t]
\centering
\includegraphics[width=0.98\textwidth]{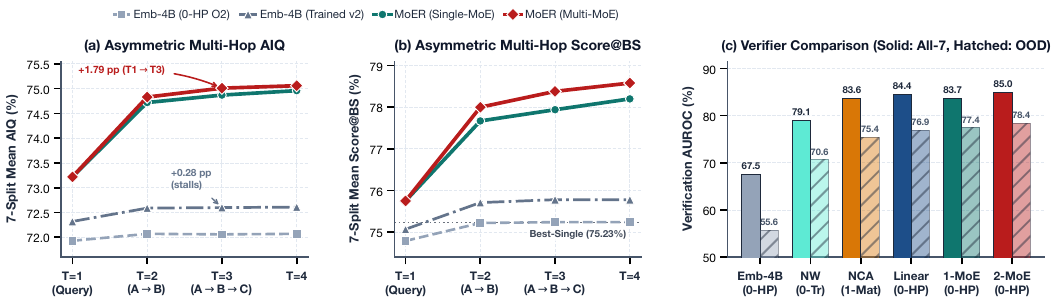}
\caption{\textbf{Asymmetric multi-hop scaling ($T{=}1{\to}4$) and verifier comparisons across 7 settings ($C_{\text{ext+ver}}$).} \textbf{(a)--(b)}~Under the same Eq.~\eqref{eq:prog-cascade} progressive policy, \texttt{Emb-4B} verifiers plateau early whereas \textsc{MoER} keeps gaining through $T{=}3$. \textbf{(c)}~On identical $\tilde{z}$ (Eq.~\ref{eq:style-debias}), all simple \textsc{MoER} verifier families substantially exceed matched 0-HP \texttt{Emb-4B} (Table~\ref{tab:app-ablation}).}
\label{fig:app-multihop}
\end{figure*}

Figure~\ref{fig:app-multihop} illustrates the asymmetric multi-hop scaling law ($T{=}1{\to}4$) and the verifier comparison from Section~\ref{sec:exp-cascade}; Algorithm~\ref{alg:plugin} and Eqs.~\eqref{eq:query-demand}--\eqref{eq:jensen-cost} document the Section~\ref{sec:method-plugin} MoE-router plug-in (\texttt{0-Emb} replacement and auxiliary \texttt{Prefix-4}); Table~\ref{tab:app-hparams} lists every reproducibility constant for standalone \textsc{MoER}, the plug-in, and all baselines.

\paragraph{Section~\ref{sec:method-plugin} plug-in query features and calibrated heads.}
For the \texttt{0-Emb} plug-in (\S\ref{sec:method-plugin}), the frozen MoE prefills prompt $x$ ($S_0$) and decodes a short $k$-token local draft ($S_k$).
At each layer $\ell$, we map span-averaged routing distributions onto the Hellinger sphere: $\mathbf{g}_0^{(\ell)} \triangleq \sqrt{p^{(\ell)}(S_0)}$, $\mathbf{g}_k^{(\ell)} \triangleq \sqrt{p^{(\ell)}(S_k)}$, and $\Delta\mathbf{g}^{(\ell)} \triangleq \mathbf{g}_k^{(\ell)} - \mathbf{g}_0^{(\ell)}$.
On $\mathcal{D}_{\text{tr}}$, we blend raw grades with fold-internal out-of-fold (OOF) response-routing predictions into a denoised quality target $r_{i,m}^{\text{den}}$.
We then fit channel-specific \emph{centered kernel alignment} (CKA) weights $w_\ell^{(0)}, w_\ell^{(k)}, w_\ell^{(\Delta)}$ against $r_{i,m}^{\text{den}}$ (for quality) and log cost (for cost).
Concatenating all $L$ weighted blocks $\mathbf{b}_\ell(x) = [\sqrt{w_\ell^{(0)}}\mathbf{g}_0^{(\ell)}, \sqrt{w_\ell^{(k)}}\mathbf{g}_k^{(\ell)}, \sqrt{w_\ell^{(\Delta)}}\Delta\mathbf{g}^{(\ell)}]$ with prompt and draft summary statistics $s_q(x)$ yields:
\begin{equation}
\label{eq:query-demand}
\phi_q(x) = \mathrm{concat}\big(\mathbf{b}_1(x),\,\dots,\,\mathbf{b}_L(x),\,s_q(x)\big).
\end{equation}

To produce leave-one-query-out auxiliary scores for the \texttt{0-Emb} plug-in (note that standalone \textsc{MoER} in \S\ref{sec:method-framework} replaces these entirely with training-free Eq.~\ref{eq:step1-nw}), we combine three direct predictors on $\phi_q(x)$---RBF kernel, multi-label logistic, and disagreement-weighted ridge---with two response-anchored heads fit on $\mathcal{D}_{\text{tr}}$: a prototype head $\mathbf{d}_m$ and a ridge target head $T_{\text{pre}}$:
\begin{equation}
\label{eq:proto-target}
\mathbf{d}_m = \frac{\tilde{\mu}_m^+ - \tilde{\mu}_m^-}{\|\tilde{\mu}_m^+ - \tilde{\mu}_m^-\|_2}, \quad \hat{\psi}_{\text{pre}}^*(x) = T_{\text{pre}}\big(q_{\text{pre}}(x)\big).
\end{equation}
From cost-aligned routing features (or embeddings in the \texttt{Ctrl} baselines), we predict scaled log cost $\hat{\mu}_m(x) \approx \log(1 + c_m/c_{\text{sc}})$ and invert via a log-normal residual correction using OOF variance $\hat{\sigma}_m^2$ and calibration factor $\rho_m$:
\begin{equation}
\label{eq:jensen-cost}
\hat{c}_m(x) = \rho_m\,c_{\text{sc}}\Big(\exp\!\big(\hat{\mu}_m(x) + \tfrac{1}{2}\hat{\sigma}_m^2\big) - 1\Big),
\end{equation}
clipped below at zero.
For \texttt{0-Emb}, we concatenate the SVD projection of $\phi_q(x)$ with leave-one-query-out quality scores when refitting each base router (Table~\ref{tab:app-hparams}).

\begin{algorithm}[t]
\caption{MoE-Router Plug-In (0-Emb) and Auxiliary Prefix-4 Check}
\label{alg:plugin}
\footnotesize
\begin{algorithmic}[1]
\REQUIRE Query $x$, pool $\{1,\dots,M\}$, base router $\mathcal{R}$, frozen MoE, bank $\mathcal{M}_{\text{train}}$, cost weight $\lambda_1$, mode $\in\{\text{0-Emb},\text{Prefix-4}\}$.
\ENSURE Selected candidate response $y_{m^*}$.
\STATE \emph{Offline:} Fit plug-in $\hat{\mathbf{p}}^{(0)}$ (Eqs.~\ref{eq:query-demand}--\ref{eq:proto-target}), $\hat{\mathbf{c}}$ (Eq.~\ref{eq:jensen-cost}), and Prefix-4 scalars ($F_m,\sigma_b,\sigma_p$) on $\mathcal{M}_{\text{train}}$.
\STATE Prefill $S_0$ + draft $S_k$ ($k{=}4/8$) $\to \phi_q(x)$ (Eq.~\ref{eq:query-demand}) \COMMENT{0 ext.\ calls}
\STATE Predict plug-in scores and $\hat{c}_m(x)$ (Eq.~\ref{eq:jensen-cost}) for all $m \in \{1,\dots,M\}$
\IF[Refit without embeddings]{mode $=$ 0-Emb}
  \STATE Refitted $\mathcal{R}$ scores $[\mathrm{SVD}(\phi_q(x)),\,\text{plug-in scores}] \to \hat{p}_{m,\text{rep}}(x)$
  \STATE $m^* \gets \arg\max_m \big[\hat{p}_{m,\text{rep}}(x) - \lambda_1\hat{c}_m(x)\big]$
\ELSE[Prefix-4 early-execution]
  \STATE $(a,b) \gets$ top-2 of frozen $\mathcal{R}$ with base scores $(S_a^{\text{base}}, S_b^{\text{base}})$
  \STATE Read first 4 MoE tokens from $(a,b)$ openings; prefill $\to (F_a, F_b)$
  \STATE $\delta_b \gets S_a^{\text{base}} - S_b^{\text{base}}$,\quad $\delta_p \gets (F_a - F_b)/2$
  \STATE $m^* \gets b$ \textbf{if} (prefixes usable \textbf{and} $\tfrac{\delta_b}{2\sigma_b} + \tfrac{\delta_p}{2\sigma_p} < 0$) \textbf{else} $a$
\ENDIF
\STATE \textbf{return} complete response $y_{m^*}$ from candidate $m^*$
\end{algorithmic}
\end{algorithm}

\begin{table*}[t]
\centering
\scriptsize
\setlength{\tabcolsep}{4.0pt}
\renewcommand{\arraystretch}{1.05}
\caption{\textbf{Complete hyperparameter and reproducibility specification across standalone \textsc{MoER}, the Section~\ref{sec:method-plugin} plug-in, extensions, and 2026 baselines.}}
\label{tab:app-hparams}
\vspace{2pt}
\resizebox{\textwidth}{!}{%
\begin{tabular}{lp{13.4cm}}
\toprule
\textbf{Module / Stage} & \textbf{Exact Configuration, Dimensions, and Hyperparameters} \\
\midrule
\multicolumn{2}{l}{\textit{Standalone \textsc{MoER} Framework (\S\ref{sec:method-framework}: 0-Train Step~1, 0-HP Step~2, 3-Hop Cascade)}} \\
Frozen MoE Backbones & \textbf{Single-MoE}: \texttt{Qwen3-30B-A3B} ($L{=}48, E{=}128$, bias-free softmax, 3.3B active; reused across Steps~1 and~2). \textbf{Multi-MoE}: adds \texttt{Gemma-4-26B-A4B} ($L{=}30, E{=}128$, 4.0B active; two models total, billing both prefills). Short draft $S_k$ uses $k{=}4$ on RouterBench/xRouteBench/SPROUT-Hard and $k{=}8$ on OpenSpec-940 (stopping early on EOS; empty drafts fall back to $S_0$). \\
Step~1 Query Retrieval (Eq.~\ref{eq:step1-nw}) & Deep-half ($50\%$--$100\%$) Hellinger prompt+draft vector $u(x) = [\sqrt{p^{(\ell)}(S_0)}, \sqrt{p^{(\ell)}(S_k)}]_{\ell \ge L/2}$; training-fold mean centering, 0-label IDF scaling $\mathrm{std}_{\text{tr}}^{-0.8}$ (removing it shifts Multi-MoE AIQ by $0.06$\,pp), $\ell_2$ unit norm $\to q(x)$. Full-bank Nadaraya--Watson retrieval over $\mathcal{M}_{\text{train}}$ with temperature $\tau_q{=}0.08$ yields both $\hat{p}_m^{(0)}(x)$ and $\hat{c}_m(x)$ with zero training. \\
Step~2 Style Debiasing (Eq.~\ref{eq:style-debias}) & Single decode-free prefill per verifier MoE over deep layers $\ell \in [\mathrm{round}(0.52L), \mathrm{round}(0.94L))$ (20 layers $[25,45)$ on \texttt{Qwen3-30B-A3B}, 12 layers $[16,28)$ on \texttt{Gemma-4-26B-A4B}; excluding shallow lexical layers and final-layer outliers), concatenating per-layer equal-weight \texttt{body\_mean} and \texttt{end\_16} (final 16 tokens) Hellinger vectors into $z^{(s)} = \mathrm{concat}_\ell[\sqrt{p^{(\ell,\text{body})}}, \sqrt{p^{(\ell,\text{end16})}}]$ ($5{,}120$d / $3{,}072$d). Zero-label per-model training-fold mean centering $z^{(s)} - \bar{z}_m^{(s)}$, followed by top-$320$ regularized PCA/ZCA whitening $W^{(s)} = (\Lambda_{320}^{(s)} + \bar{\nu}^{(s)} I)^{-1/2}U_{320}^{(s)\top}$ fit on up to $4{,}500$ subsampled unlabeled training responses ($\bar{\nu}^{(s)} = \mathrm{mean}(\Lambda_{320}^{(s)})$, zero tuned HPs) and $\ell_2$ unit norm $\to \tilde{z}^{(s)}$. \\
Step~2 0-HP Kernel (Eq.~\ref{eq:kernel-verify}) & $K_j = (1 + e^{-\gamma_q \|q - q_j\|_2})\,e^{-\gamma_r \|\tilde{z} - \tilde{z}_j\|_2}$ with canonical median Euclidean bandwidths $\gamma_q = 1/\mathrm{median}(d_q)$, $\gamma_r = 1/\mathrm{median}(d_r)$ and ridge weight $\lambda_{\text{reg}}{=}1.0$ (zero tuned HPs; unit bandwidth $\gamma_q{=}\gamma_r{=}1$ trails by $0.07$\,pp AIQ). Solved in closed form via Cholesky over up to $1{,}600$ stratified training anchors (all $(x_j, m_j)$ entries if $N_{\text{tr}}M{\le}1{,}600$), predicting residual $r_{j,m_j} - \bar{r}_{m_j}$ and clipping $\hat{P} \in [0, 1]$. Multi-MoE averages the per-backbone response cosine similarities inside $\|\tilde{z} - \tilde{z}_j\|_2$ with zero extra parameters. \\
Verifier Family Spectrum & Evaluated on the exact same $\tilde{z}$: \textbf{\textsc{MoER-NW}} (100\% training-free, 1\,HP: 50/50 average of same-model and all-bank $K{=}32$ nearest-response voting with Zelnik-Manor--Perona local scale $\tau_i = \max(s_{(1)} - s_{(K/2)}, 10^{-3})$ and 0-parameter Bayes logit prior shift $\mathrm{logit}(\bar{r}_m)-\mathrm{logit}(\bar{r}_{\text{all}})$), \textbf{\textsc{MoER-NCA}} (single linear projection $V \in \mathbb{R}^{128 \times d}$, $\ell_2{=}10^{-3}$, 220 Adam steps, $K{=}32$ $\tau{=}0.08$), and \textbf{\textsc{MoER-Linear}} (default $\ell_2$ logistic regression $C{=}1.0$, 0\,HP, on $[\tilde{z}, \text{one-hot}(m)]$). \\
Step~3 Cascade Grid (Eq.~\ref{eq:prog-cascade}) & $T{=}3$ progressive confidence-threshold sweep: $\lambda_1 \in \{0\} \cup \mathrm{geomspace}(5{\times}10^{-3}, 25)/c_{\text{scale}}$ (13 pts), $\rho_\lambda \in \{0, 0.15, 0.40, 0.80\}$ ($\lambda_2{=}\rho_\lambda\lambda_1$, $\lambda_3{=}0.15\lambda_2$), $\theta_1 \in \{0.45, 0.58, 0.68, 0.76, 0.83, 0.89, 0.94, 0.98\}$, $\rho_\theta \in \{0.60, 0.80, 0.95\}$ ($\theta_2{=}\rho_\theta\theta_1$), $\tau_{\text{skip}} \in \{0.88, 0.96, 1.01\}$, unioned with query-only policies ($\lambda_1 \in \{0\} \cup \mathrm{geomspace}(10^{-4}, 10^3)/c_{\text{scale}}$ retrospective; 71 pts on $[10^{-3}, 60]/c_{\text{scale}}$ for prospective selection). \\
Prospective Selector & Strictly inside each training fold using query-grouped 5-fold block-Gram OOF verification scores (zero test leakage) and training-fold Best-Single $(a_{\text{BS}}^{\text{tr}}, c_{\text{BS}}^{\text{tr}})$: for budget cap $\gamma c_{\text{BS}}^{\text{tr}}$ ($\gamma \in \{0.50, 1.00\}$), pick $\arg\max_{\pi : \bar{c}_{\text{tr}}(\pi)\le \gamma c_{\text{BS}}^{\text{tr}}} \bar{r}_{\text{tr}}(\pi)$ (infeasible fallback: min-cost policy); for Target-95\%, pick $\arg\min_{\pi : \bar{r}_{\text{tr}}(\pi)\ge 0.95 a_{\text{BS}}^{\text{tr}}} \bar{c}_{\text{tr}}(\pi)$ (infeasible fallback: max-score policy). Analytical rate-matched random stopping matches the split's realized hop-2 and hop-3 escalation rates $(p_{\text{esc2}}, p_{\text{esc3}})$ over the exact same $(m_1, m_2^*, m_3^*)$ ladder and verifier winner rule; 2,000 query-level bootstrap resamples hold predictions and policies fixed. \\
\midrule
\multicolumn{2}{l}{\textit{Section~\ref{sec:method-plugin} MoE-Router Plug-In (0-Emb), Auxiliary Prefix-4, \& 2026 Baselines}} \\
Plug-In Features \& Heads & Eq.~\eqref{eq:query-demand} stacks $3LE{=}18{,}432$ CKA-weighted routing features (vs.\ OOF-denoised targets $r_{i,m}^{\text{den}} = 0.60\,r_{i,m} + 0.40\,\hat{s}_{i,m}^{\text{oof}}$ and scaled log costs) + summary stats $s_q(x)$. Five plug-in heads (RBF 1,200 landmarks, multi-label logistic, disagreement ridge, prototype Eq.~\ref{eq:proto-target}, target ridge) supply $4M$ LOO scores concatenated with 160d SVD of $\phi_q(x)$ for \texttt{0-Emb}; cost head Eq.~\eqref{eq:jensen-cost} uses $c_{\text{sc}}{=}\mathrm{median}(c_{\text{tr}})$, $\hat{\sigma}_m^2 \in [0, 2.5]$, $\rho_m \in [0.5, 2.0]$. \\
Auxiliary Prefix-4 & Offline replay over first 4 \texttt{Qwen3-30B-A3B} tokens per top-2 candidate ($940$ ID / $940$ OOD OpenSpec, $5{,}472$ ID / $36{,}481$ OOD RouterBench-36.5K, $3{,}729$ ID / $8{,}217$ OOD xRouteBench); within-query centered ridge scorer over IDF-weighted 4-token routing patterns; empty/invalid openings abstain ($\delta_p{=}0$). \\
Base Routers \& 2026 Models & \textbf{CARROT / HybridLLM}: per-model $\ell_2$ logistic regression ($C{=}1.0$; 128d SVD if $N_{\text{tr}}{>}8{,}000$) paired with Eq.~\eqref{eq:step1-select}. Same 7-setting query-only protocol on 32d SVD unit embeddings ($\ell_2{=}1.0$, 2-fold inner Platt) for \textbf{UniRoute} \citep{jitkrittum2026uniroute} ($K$-cluster softmax, $K{=}\min(24,\max(10,\lfloor N_{\text{tr}}/50\rfloor))$) and \textbf{EquiRouter (local adaptation)} \citep{lai2026equirouter} (rank-8 bilinear net, $0.55$ calibrated BCE $+ 0.45$ cost-aware pairwise logistic loss over $R_m = r_{i,m}(1{-}0.08\,\tilde{c}_m)$). \\
Cascading Baselines & Strictly fold-internal on frozen \texttt{Emb-4B} (PCA-64 per channel on unit query $q$, 64-tok response $r$, and $r{-}q$, plus $\langle q,r\rangle$, $\|r{-}q\|_2$, $\log(1{+}|y|)$, per-model length z-score, and one-hot $m$; 2-layer MLP with 128 hidden units, LayerNorm, ReLU, dropout $0.1$, AdamW $\text{wd}{=}10^{-2}$, 18 epochs, BCE; billed at exact \texttt{Emb-4B} $v_m$, $6.0$\,ms/$\$0.58{\times}10^{-5}$ on USD pools and proportional active FLOPs on OpenSpec-940, zero verifier fee on terminal unconditional hops). \textbf{FrugalGPT} \citep{chen2023frugalgpt}: training-fold ascending-cost chains up to $T{=}3$ with greedy threshold stopping $g(x,y_{m_h})\ge\theta_h$ ($69.46\%$ VerAUC; $\ell_2$-logistic control yields $69.78\%$ AIQ; full-chain $T{=}M$ yields $67.96\%$ AIQ). \textbf{AutoMix} \citep{aggarwal2024automix}: query-grouped 5-fold OOF scores calibrate 16-bin PAVA-monotone POMDP likelihoods $O_m(b\mid r)$ ($\alpha{=}1$, $68.69\%$ VerAUC, Brier $0.2014$ vs.\ $0.2248$ raw MLP) and conditional transitions $P(r_{m'}\mid r_m)$ strictly inside $\mathcal{D}_{\text{tr}}$, solving backward-induction Bellman VOI (accept, escalate with/without verification, or direct-skip to tier~3) across 120 $\lambda$ values over ascending-cost $T{\le}3$ tiers ($\ell_2$-logistic control: $69.48\%$ AIQ). \\
\midrule
\multicolumn{2}{l}{\textit{Zero-Label Onboarding (\S\ref{sec:method-ext}) \& High-Budget Extension (Appendix~\ref{app:exp})}} \\
LOMO Onboarding (Eq.~\ref{eq:lomo}) & Seen-pooled standardization over $\mathcal{S}$ $\to$ clip $[-12, 12]$ $\to$ unit norm; zero-intercept ridge $f_\Delta$ selects $\lambda_{\text{reg}} \in \{2, 8, 25, 80, 250\}$ via 3-fold CV with slope clipped to $[0.8, 1.5]$; \texttt{PeerBlend} averages $0.5\,p_{\text{abs}}{+}0.5\,p_{\text{peer}}$. \\
Dual-Order \texttt{1-vs-1} \& Judge & Top-2 shortlist scored by odd-RBF kernel ridge over both orders $(x, y_a, y_b)$ and $(x, y_b, y_a)$ (5 splits: 4 ID + OpenSpec OOD). Greedy generative judge (\texttt{max\_new\_tokens}${=}256$) requests \texttt{Final Verdict: [[A]]/[[B]]}; both orders parse on $24.3\%/22.2\%$ (\texttt{Qwen3.6} ID/OOD) and $29.4\%/28.7\%$ (\texttt{Gemma-4}) due to $69.0\%/64.7\%$ cap truncation (order consistency $51.3\%/46.9\%$ and $33.7\%/35.9\%$ among both-parsed pairs; lenient regex matches within $0.01$\,pp). Unparsed, single-order, or conflicting pairs fall back to Step~1 candidate $a$. \\
\bottomrule
\end{tabular}%
}
\end{table*}

\begin{table*}[t]
\centering
\scriptsize
\setlength{\tabcolsep}{3.6pt}
\caption{\textbf{Per-router MoE-router plug-in audit across twelve 2024--2026 router configurations.} Left: 7-split mean query-only AIQ, ML-AUROC, and Sav95\% under zero-embedding replacement (\textbf{0-Emb}). Right: offline Prefix-4 replay grade gain ($\Delta$Score, pp) over each router's first choice across 60 evaluations ($45{,}638$ queries; 58/60 wins).}
\label{tab:exp-plugin}
\vspace{2pt}
\resizebox{\textwidth}{!}{%
\begin{tabular}{lccc|cc|cc|ccc}
\toprule
& \multicolumn{3}{c}{\textbf{Query-Only AIQ (\%)}} & \multicolumn{2}{c}{\textbf{ML-AUROC (\%)}} & \multicolumn{2}{c}{\textbf{Sav95\%}} & \multicolumn{3}{c}{\textbf{Prefix-4 $\Delta$Score (pp)}} \\
\cmidrule(lr){2-4}\cmidrule(lr){5-6}\cmidrule(lr){7-8}\cmidrule(lr){9-11}
\textbf{Base Router Configuration} & Base & Ctrl & \textbf{0-Emb} & Base & \textbf{0-Emb} & Base & \textbf{0-Emb} & \texttt{Emb-4B} & Dense-7B & \textbf{MoE-4} \\
\midrule
Avengers-Pro (minmax) & 69.36 & 70.91 & \textbf{71.81} & 49.62 & \textbf{54.74} & 37.5 & \textbf{59.9} & +0.61 & +1.98 & \textbf{+2.31} \\
Avengers-Pro (raw)    & 69.53 & 71.17 & \textbf{72.03} & 56.88 & \textbf{64.70} & 39.9 & \textbf{58.7} & +0.42 & +1.78 & \textbf{+2.55} \\
JiSi-Retrieval (2026) & 69.64 & 70.98 & \textbf{71.61} & 59.45 & \textbf{66.33} & 37.0 & \textbf{53.0} & +0.30 & +1.82 & \textbf{+2.69} \\
RouteLLM (Pairwise)   & 68.95 & 70.98 & \textbf{71.05} & 48.53 & \textbf{51.04} & 40.0 & \textbf{56.4} & +0.40 & +1.60 & \textbf{+1.89} \\
RouterDC (Contrast.)  & 68.58 & 70.97 & \textbf{71.24} & 47.72 & \textbf{58.03} & 34.8 & \textbf{54.3} & +0.19 & +0.91 & \textbf{+1.88} \\
IRT-Router (ACL'25)   & 69.93 & 71.32 & \textbf{72.18} & 59.36 & \textbf{69.69} & 42.2 & \textbf{61.0} & +0.57 & +1.94 & \textbf{+2.41} \\
EmbedLLM (ICLR'25)    & 69.51 & 70.87 & \textbf{71.88} & 60.00 & \textbf{69.21} & 42.5 & \textbf{59.1} & +0.54 & +2.06 & \textbf{+2.44} \\
GraphRouter (ICLR'25) & 69.36 & 71.08 & \textbf{71.80} & 58.99 & \textbf{65.72} & 34.7 & \textbf{56.0} & +0.25 & +1.94 & \textbf{+2.69} \\
CARROT / HybridLLM    & 69.48 & 70.72 & \textbf{72.26} & 61.10 & \textbf{69.55} & 41.5 & \textbf{61.8} & +0.35 & +1.88 & \textbf{+2.30} \\
RouterBench MLP       & 68.83 & 70.06 & \textbf{70.77} & 60.61 & \textbf{66.63} & 40.5 & \textbf{55.8} & +0.86 & +2.03 & \textbf{+2.83} \\
\midrule
\rowcolor{moetintteal}
\textbf{10-Router Macro Mean} & 69.32 & 70.91 & \textbf{71.66} & 56.23 & \textbf{63.56} & 39.0 & \textbf{57.7} & +0.45 & +1.79 & \textbf{+2.40} \\
\midrule
UniRoute (ICLR'26)      & 70.32 & 72.03 & \textbf{72.39} & 62.26 & \textbf{69.53} & 45.9 & \textbf{62.1} & -- & -- & -- \\
EquiRouter (NeurIPS'26, local) & 71.38 & \textbf{72.55} & 72.51 & 63.40 & \textbf{71.64} & 54.4 & \textbf{64.5} & -- & -- & -- \\
\bottomrule
\end{tabular}%
}
\end{table*}

\section{Extended Experimental Results}
\label{app:exp}

\begin{table*}[t]
\centering
\small
\caption{\textbf{Ablations and verifier comparisons across all 7 settings ($C_{\text{ext+ver}}$, $T{=}3$ unless noted).} We report 7-split mean verifier AUROC (\textbf{VerAUC}), overall and OOD \textbf{AIQ}, \textbf{Score@BS} (\textbf{S@BS}), \textbf{Sav95\%}, and splits $\ge$Best-Single (\textbf{$\ge$BS}).}
\label{tab:app-ablation}
\vspace{2pt}
\begin{tabular*}{\textwidth}{@{\extracolsep{\fill}}lcccccc@{}}
\toprule
\textbf{Variant} & VerAUC & AIQ & OOD & S@BS & Sav95\% & $\ge$BS \\
\midrule
\texttt{Emb-4B} (0-HP Kernel, $T{=}3$) & 67.53 & 72.06 & 68.95 & 75.24 & 60.9 & 3/7 \\
Cheap-First + Single-MoE Ver.\ ($T{=}3$) & 83.70 & 72.77 & 70.82 & 77.53 & 67.6 & 6/7 \\
\textsc{MoER} Step~1 Only (0-Train, $T{=}1$) & 67.94 & 73.22 & 70.71 & 75.75 & 71.6 & 4/7 \\
\midrule
\multicolumn{7}{l}{\textit{Multi-MoE ($T{=}3$) Feature, Debiasing \& Bandwidth Ablations}} \\
\quad w/o \texttt{end\textsubscript{16}} (\texttt{body} only) & 83.62 & 74.55 & 71.94 & 77.82 & 80.2 & 7/7 \\
\quad w/o ZCA Whitening & 84.38 & 74.67 & 72.00 & 78.19 & 78.9 & 6/7 \\
\quad w/o Query Factor ($K_r$ only) & 84.45 & 74.91 & 72.21 & 78.23 & 79.2 & 7/7 \\
\quad w/o Per-Model Centering & 84.80 & 74.97 & 72.38 & 78.25 & 80.2 & 7/7 \\
\quad Unit Bandwidth ($\gamma{=}1, \lambda_{\text{reg}}{=}1$) & 84.76 & 74.94 & 72.35 & 78.28 & 78.9 & 7/7 \\
\midrule
\multicolumn{7}{l}{\textit{Verifier Family Spectrum (Same 2-Line $\tilde{z}$, $T{=}3$) \& Hop Depth}} \\
\textsc{MoER-NW} (0-Train, 1\,HP, Single-MoE) & 79.07 & 74.33 & 71.59 & 77.43 & 78.5 & 5/7 \\
\textsc{MoER-NCA} (1 Matrix $V$, Multi-MoE) & 83.57 & 74.87 & 72.02 & 77.97 & \textbf{80.5} & 6/7 \\
\textsc{MoER-Linear} ($C{=}1$, 0\,HP, Multi-MoE) & 84.42 & 74.91 & 72.23 & 78.25 & 79.5 & 7/7 \\
\textsc{MoER} (Single-MoE / Multi-MoE, $T{=}2$) & 83.70/84.95 & 74.72/74.83 & 72.24/72.15 & 77.67/78.00 & 79.6/79.1 & 6/7 / 7/7 \\
\rowcolor{moetintteal}
\textbf{\textsc{MoER} (Single-MoE, 0-HP, $T{=}3$)} & 83.70 & 74.87 & \textbf{72.47} & 77.94 & 79.7 & 6/7 \\
\rowcolor{moetintteal}
\textbf{\textsc{MoER} (Multi-MoE, 0-HP, $T{=}3$)} & \textbf{84.95} & \textbf{75.01} & 72.40 & \textbf{78.38} & 79.8 & \textbf{7/7} \\
\bottomrule
\end{tabular*}
\end{table*}

This section provides complete breakdowns supporting Section~\ref{sec:exp}:
\begin{itemize}[leftmargin=1.1em,itemsep=2pt,topsep=2pt]
\item \textbf{Per-router plug-in audit (Table~\ref{tab:exp-plugin}):} All twelve configurations improve in 7-split mean AIQ ($+1.13$ to $+2.78$\,pp) and Sav95\% ($+10.2$ to $+22.5$\,pp) under zero-embedding representation replacement, and all ten Prefix-4 configurations outperform 4-token \texttt{Emb-4B} and 7B dense verifiers.
\item \textbf{Prospective frozen policies and stopping ablations (Table~\ref{tab:app-prospective}):} Reports held-out score, realized cost (including \texttt{Emb-4B} per-split cost), verification and 2nd/3rd-hop escalation rates, and paired 95\% bootstrap CIs at both 50\%-BS and 100\%-BS targets for Single-MoE and Multi-MoE ($T{=}3$). Under unbuffered Target-95\%, Single-MoE averages $68.54\%$ at $11.4\%$ BS ($3/7$ strict attainment) and Multi-MoE averages $68.46\%$ at $11.5\%$ BS ($2/7$), versus $68.73\%$ at $15.9\%$ BS ($3/7$) for \texttt{Emb-4B}.
\item \textbf{End-to-end $C_{\text{end}}$, matched 64-token verifier, and Step~1 controls (Table~\ref{tab:app-cend}):} Audits query-inclusive Sav95\% ($C_{\text{end}}$) for Single-MoE and Multi-MoE ($T{=}3$; matched 0-HP \texttt{Emb-4B} $T{=}3$ averages $59.4\%$), alongside the 7-split matched-span 64-token verifier control (answers $>64$ tokens: $57.5\%$ OpenSpec, $33.5\%$ RouterBench, $45.1\%/51.7\%$ xRouteBench OOD/ID, $92.1\%$ SPROUT-Hard) and Step~1 ablations.
\item \textbf{Zero-label LOMO onboarding audit (Table~\ref{tab:app-lomo}):} Reports all four newcomer/regime rows under matched blending alongside peer-only Eq.~\eqref{eq:lomo} ($87.2\%$ pooled recovery, $91.9\%$ mean-of-ratios). Independently, our 0-HP Multi-MoE kernel (Eq.~\ref{eq:kernel-verify}) trained solely on seen peers verifies unseen newcomer answers at $93.08/75.32\%$ (Gemma-3 ID/OOD) and $85.43/72.87\%$ (GPT-4 ID/OOD) AUROC, versus $74.39/40.65\%$ and $76.51/56.81\%$ for matched 0-HP \texttt{Emb-4B}.
\item \textbf{High-budget dual-order \texttt{1-vs-1} reranking and same-backbone controls (Tables~\ref{tab:app-spectrum}--\ref{tab:app-controls}):} Under a separate high-budget setting where all candidates generate answers (not used by the \S\ref{sec:method-framework} main cascade), we shortlist the top two answers $(y_a, y_b)$ by Step~2 score and run the frozen MoE twice---once in each order $(x, y_a, y_b)$ and $(x, y_b, y_a)$---with a swap-antisymmetric pairwise scorer whose sign reverses upon swapping (Table~\ref{tab:app-hparams}). Across 5 splits, this raises mean accuracy from $79.89\%$ (first choice) to $80.99\%$ (Table~\ref{tab:app-spectrum}), and Table~\ref{tab:app-controls} reports matched-checkpoint \texttt{mlp.gate} vs.\ dense, output-head, and decoded-judge controls on the same Top-2 shortlist.
\end{itemize}

\begin{table*}[t]
\centering
\scriptsize
\setlength{\tabcolsep}{2.8pt}
\caption{\textbf{Held-out score and realized cost ($C_{\text{ext+ver}}$, \% of $c_{\text{BS}}$) of frozen policies ($T{=}3$) with paired 95\% bootstrap CIs.} Thresholds are selected inside training folds (Table~\ref{tab:app-hparams}). \textbf{Ver/E2/E3}: verification and hop-2/3 rates (\%); \textbf{1M}: Single-MoE; \textbf{Adap.\ vs.\ Rand}: vs.\ rate-matched random stopping.}
\label{tab:app-prospective}
\vspace{2pt}
\resizebox{\textwidth}{!}{%
\begin{tabular}{l c cc ccc ccc}
\toprule
& & \multicolumn{2}{c}{\textbf{Query-Only Emb-4B}} & \multicolumn{3}{c}{\textbf{Single-MoE ($T{=}3$, Frozen)}} & \multicolumn{3}{c}{\textbf{Single-MoE Paired 95\% CI (pp)}} \\
\cmidrule(lr){3-4}\cmidrule(lr){5-7}\cmidrule(lr){8-10}
\textbf{Setting} & \textbf{BS} & Score & Cost & Score & Cost & Ver/E2/E3 & vs.\ Best-Single & vs.\ Emb-4B & Adap.\ vs.\ Rand \\
\midrule
\multicolumn{10}{l}{\textit{Panel A: 50\%-BS Target (Single-MoE: $\le 50\%$ on 3/7, $\le 100\%$ on 7/7; Multi-MoE: $\le 50\%$ on 4/7, $\le 100\%$ on 7/7)}} \\
OpenSpec ID & 70.53 & 71.38 & 38.5\% & \textbf{74.26} & 52.8\% & 94/60/35 & $+3.72\,[+1.28,+6.06]$ & $+2.87\,[+0.85,+4.89]$ & $+4.22\,[+2.91,+5.56]$ \\
OpenSpec OOD & 70.53 & 69.68 & 67.5\% & \textbf{73.72} & 80.5\% & 100/82/44 & $+3.19\,[+0.74,+5.43]$ & $+4.04\,[+2.02,+6.17]$ & $+1.63\,[+0.98,+2.29]$ \\
RouterBench ID & 74.16 & 73.61 & 51.0\% & \textbf{74.80} & 46.0\% & 92/30/2 & $+0.64\,[-0.44,+1.78]$ & $+1.19\,[+0.14,+2.23]$ & $+2.07\,[+1.31,+2.86]$ \\
RouterBench OOD & 74.16 & \textbf{73.88} & 93.8\% & 73.12 & 47.8\% & 86/27/0 & $-1.04\,[-2.01,-0.14]$ & $-0.76\,[-1.75,+0.14]$ & $+2.43\,[+1.74,+3.09]$ \\
xRouteBench ID & 80.54 & 76.37 & 64.4\% & \textbf{78.84} & 68.6\% & 100/75/35 & $-1.70\,[-2.77,-0.68]$ & $+2.47\,[+1.40,+3.55]$ & $+7.56\,[+6.91,+8.19]$ \\
xRouteBench OOD & 77.35 & 71.21 & 48.4\% & \textbf{76.33} & 56.9\% & 100/47/16 & $-1.02\,[-1.68,-0.37]$ & $+5.12\,[+4.37,+5.87]$ & $+2.98\,[+2.61,+3.36]$ \\
SPROUT-Hard ID & 79.37 & 81.56 & 44.2\% & \textbf{83.55} & 49.2\% & 98/76/28 & $+4.18\,[+2.97,+5.34]$ & $+1.98\,[+0.96,+2.96]$ & $+2.21\,[+1.80,+2.65]$ \\
\rowcolor{moetintgray}
\textbf{7-Split Mean (50\%-BS, 1M)} & 75.23 & 73.96 & 58.3\% & \textbf{76.37} & 57.4\% (3/7$\le$50\%) & 95.5/56.9/23.0 & $\mathbf{+1.14}$ (3/7 sig.) & $\mathbf{+2.42}$ (6/7 sig.) & $\mathbf{+3.30}$ (7/7 sig.) \\
\textit{Multi-MoE ($T{=}3$) 7-Split Mean} & 75.23 & 73.96 & 58.3\% & 75.62 & 58.0\% (4/7$\le$50\%) & 96.2/50.0/16.3 & $+0.38$ (2/7 sig.) & $+1.66$ (4/7 sig.) & $\mathbf{+3.75}$ (7/7 sig.) \\
\midrule
\multicolumn{10}{l}{\textit{Panel B: 100\%-BS Target (Single-MoE: $\le 100\%$ on 4/7; Multi-MoE: $77.98\%$ @ $101.8\%$, 5/7 sig.\ over BS, 0 neg.)}} \\
OpenSpec ID & 70.53 & 72.98 & 71.7\% & \textbf{76.49} & 92.3\% & 98/75/30 & $+5.96\,[+3.94,+7.98]$ & $+3.51\,[+1.60,+5.32]$ & $+3.16\,[+2.23,+4.13]$ \\
OpenSpec OOD & 70.53 & 70.00 & 85.9\% & \textbf{73.83} & 113.6\% & 100/98/17 & $+3.30\,[+1.28,+5.11]$ & $+3.83\,[+2.12,+5.64]$ & $+0.39\,[-0.13,+0.94]$ \\
RouterBench ID & 74.16 & 74.56 & 85.8\% & \textbf{75.30} & 68.1\% & 86/24/5 & $+1.14\,[+0.10,+2.16]$ & $+0.75\,[-0.28,+1.79]$ & $+1.51\,[+0.78,+2.22]$ \\
RouterBench OOD & 74.16 & \textbf{74.11} & 100.0\% & 72.97 & 88.0\% & 94/56/2 & $-1.19\,[-1.81,-0.63]$ & $-1.14\,[-1.75,-0.56]$ & $+1.75\,[+1.26,+2.27]$ \\
xRouteBench ID & 80.54 & 77.98 & 80.3\% & \textbf{82.01} & 126.7\% & 100/73/30 & $+1.47\,[+0.68,+2.23]$ & $+4.03\,[+3.06,+4.99]$ & $+3.01\,[+2.55,+3.46]$ \\
xRouteBench OOD & 77.35 & 73.53 & 79.9\% & \textbf{77.93} & 112.0\% & 100/59/33 & $+0.58\,[+0.02,+1.13]$ & $+4.40\,[+3.75,+5.01]$ & $+2.07\,[+1.75,+2.39]$ \\
SPROUT-Hard ID & 79.37 & 81.63 & 47.5\% & \textbf{84.09} & 91.5\% & 98/68/11 & $+4.72\,[+3.56,+5.79]$ & $+2.45\,[+1.47,+3.40]$ & $+1.10\,[+0.67,+1.54]$ \\
\rowcolor{moetintgray}
\textbf{7-Split Mean (100\%-BS, 1M)} & 75.23 & 74.97 & 78.7\% & \textbf{77.52} & 98.9\% (4/7$\le$100\%) & 96.6/64.8/18.2 & $\mathbf{+2.28}$ (6/7 sig.) & $\mathbf{+2.55}$ (5/7 sig.) & $\mathbf{+1.86}$ (6/7 sig.) \\
\rowcolor{moetintteal}
\textbf{Multi-MoE ($T{=}3$) 7-Split Mean} & 75.23 & 74.97 & 78.7\% & \textbf{77.98} & 101.8\% (4/7$\le$100\%) & 98.8/60.6/25.3 & $\mathbf{+2.75}$ (5/7 sig.) & $\mathbf{+3.01}$ (5/7 sig.) & $\mathbf{+2.21}$ (5/7 sig.) \\
\bottomrule
\end{tabular}%
}
\end{table*}

\begin{table*}[t]
\centering
\scriptsize
\setlength{\tabcolsep}{3.4pt}
\caption{\textbf{End-to-end $C_{\text{end}}$ query-overhead sensitivity and 7-split attribution controls ($T{=}3$).} \textbf{Panel~A} adds Step~1 cost $C_q$ (Table~\ref{tab:app-workloads}) to Sav95\% for \texttt{Emb-4B}, Single-MoE (\textbf{1M}), and Multi-MoE (\textbf{MM}), with break-even $C_q$. \textbf{Panel~B} audits 64-token verifiers and Step~1 variants.}
\label{tab:app-cend}
\vspace{2pt}
\resizebox{\textwidth}{!}{%
\begin{tabular}{lcccc|lccc}
\toprule
\multicolumn{5}{c|}{\textbf{Panel A: Retrospective End-to-End $C_{\text{end}}$ Sav95\%}} & \multicolumn{4}{c}{\textbf{Panel B: 7-Split Attribution Controls ($T{=}3$)}} \\
\cmidrule(lr){1-5}\cmidrule(lr){6-9}
\textbf{Setting} & \textbf{Emb Q-Only} & \textbf{1M ($T{=}3$)} & \textbf{MM ($T{=}3$)} & \textbf{Break-Even $C_q$} & \textbf{Controlled Variant} & \textbf{VerAUC} & \textbf{AIQ / S@BS} & \textbf{Sav95\%} \\
\midrule
OpenSpec ID & \textbf{90.5\%} & 90.4\% & 90.4\% & 5,514 FLOPs & \multicolumn{4}{l}{\textit{Matched 64-Tok Verifier (fixed 0-train Step~1 \& 0-HP kernel)}} \\
OpenSpec OOD & 59.5\% & \textbf{78.6\%} & 75.7\% & 4,812 FLOPs & \quad Step~1 Only (0-train \textsc{MoER}) & 67.94 & 73.22 / 75.75 & 71.6 \\
RouterBench ID & 89.4\% & 90.6\% & \textbf{91.0\%} & 4,319\,ms & \quad $+$ \texttt{Emb-4B} (64-tok, 2560d) & 70.36 & 73.33 / 75.90 & 74.1 \\
RouterBench OOD & 43.4\% & \textbf{84.4\%} & 84.3\% & 4,023\,ms & \quad $+$ \texttt{MoE Routing} (64-tok, 4L) & 79.45 & 74.04 / 76.65 & 78.0 \\
xRouteBench ID & 32.4\% & 47.0\% & \textbf{47.6\%} & 246\,ms & \quad $+$ \texttt{MoE Full} (1024-tok, 1M) & \textbf{83.70} & \textbf{74.87} / \textbf{77.94} & \textbf{79.7} \\
xRouteBench OOD & 18.6\% & 58.0\% & \textbf{60.8\%} & 297\,ms & \multicolumn{4}{l}{\textit{Step~1 Query-Only Ablation (0-Train vs.\ Trained, $T{=}1$)}} \\
SPROUT-Hard ID & \textbf{91.9\%} & 91.6\% & 91.6\% & 4,775\,ms & \quad \texttt{Emb-4B} (0-Train / RBF) & 64.5/66.6 & 71.93 / 72.32\textsuperscript{\dag} & 59.3 / 62.3 \\
\rowcolor{moetintteal}
\textbf{7-Split Mean} & 60.8\% & 77.2\% & \textbf{77.3\%} & $9.7\times$--$188.7\times$ $C_q$ & \quad \texttt{MoER} S1 (Plain / IDF80) & 67.1/\textbf{67.9} & 73.06 / \textbf{73.22}\textsuperscript{\dag} & 69.1 / \textbf{71.6} \\
\bottomrule
\end{tabular}%
}
\vspace{1pt}
\raggedright{\scriptsize \textsuperscript{\dag}AIQ (\%) per listed Step~1 variant (\texttt{Emb-4B} S@BS: $74.79 / 75.07$; \texttt{MoER} S1 S@BS: $75.59 / 75.75$); all variants attain Sav95\% on 7/7 splits.}
\end{table*}

\begin{table*}[t]
\centering
\scriptsize
\setlength{\tabcolsep}{3.0pt}
\caption{\textbf{Zero-label LOMO onboarding across held-out newcomers (Gemma-3-27B on OpenSpec-940; GPT-4 on RouterBench).} Every arm uses unlabeled newcomer probes (\textbf{Probes}/fold), graded peers, and a shared \texttt{Emb-4B} query head. \textbf{Peer-Mean} sets $f_\Delta{\equiv}0$ in Eq.~\eqref{eq:lomo}; \textbf{Rec.} reports recovery of supervised gain (\textbf{Sup.} over \textbf{NoNew}).}
\label{tab:app-lomo}
\vspace{2pt}
\resizebox{\textwidth}{!}{%
\begin{tabular}{lc c c c ccccc c}
\toprule
\textbf{Setting (Newcomer)} & \textbf{Probes} & \textbf{NoNew} & \textbf{Alw-New} & \textbf{Sup.} & \textbf{Peer-Mean} & \textbf{Emb Blend} & \textbf{Dense Blend} & \textbf{\textsc{MoER} Blend} & \textbf{\textsc{MoER} Peer} & \textbf{Rec.} \\
\midrule
OpenSpec ID (Gemma-3) & 752 & 65.96 & 70.53 & 70.96 & 66.28 & 66.49 & 70.74 & 70.43 & \textbf{71.28} & 106.4\% \\
OpenSpec OOD (Gemma-3) & 752 & 62.66 & 70.53 & 68.19 & 62.66 & 62.55 & 68.19 & \textbf{69.15} & 68.40 & 103.8\% \\
RouterB.\ ID (GPT-4) & 1,600 & 65.07 & 74.16 & 75.11 & 65.08 & 65.15 & 72.20 & 70.98 & \textbf{72.75} & 76.5\% \\
RouterB.\ OOD (GPT-4) & 1,725--1,920 & 59.62 & 74.16 & 71.98 & 59.60 & 60.04 & 68.77 & 67.97 & \textbf{69.61} & 80.8\% \\
\midrule
\rowcolor{moetintteal}
\textbf{4-Split Mean (2 Models)} & -- & 63.33 & 72.35 & 71.56 & 63.41 & 63.56 & 69.98 & 69.63 & \textbf{70.51} & \textbf{87.2\%} \\
\bottomrule
\end{tabular}%
}
\end{table*}

\begin{table*}[t]
\centering
\scriptsize
\setlength{\tabcolsep}{6.0pt}
\caption{\textbf{High-budget dual-order \texttt{1-vs-1} verification across 5 splits of four benchmarks.} All candidates generate answers; \texttt{Qwen3.6-35B-A3B} duels the Step~2 Top-2 shortlist in both orders (raising mean accuracy from $79.89\%$ to $80.99\%$).}
\label{tab:app-spectrum}
\vspace{2pt}
\begin{tabular}{lcccc}
\toprule
\textbf{Benchmark / Split} & \textbf{Best-Single} & \textbf{Avengers-Pro (Query-Only Ref.)} & \textbf{\textsc{MoER} 1-Duel} & \textbf{$\Delta$ vs.\ Emb} \\
\midrule
OpenSpec-940 ID  & 70.53 & 71.28 & \textbf{80.43} & +9.15 \\
OpenSpec-940 OOD & 70.53 & 68.94 & \textbf{78.72} & +9.78 \\
RouterBench ID   & 74.16 & 74.02 & \textbf{75.68} & +1.66 \\
xRouteBench ID   & 80.54 & 77.69 & \textbf{84.08} & +6.39 \\
SPROUT-Hard ID   & 79.37 & 82.10 & \textbf{86.03} & +3.93 \\
\midrule
\rowcolor{moetintteal}
\textbf{5-Split Mean} & 75.03 & 74.81 & \textbf{80.99} & \textbf{+6.18} \\
\bottomrule
\end{tabular}
\end{table*}

\begin{table*}[t]
\centering
\scriptsize
\setlength{\tabcolsep}{5.2pt}
\caption{\textbf{Matched-backbone readout controls on OpenSpec-940 (ID / OOD) and batch-1 pairwise latency.} Accuracy is evaluated on the fixed Top-2 shortlist (\texttt{Qwen3.6-35B-A3B} / \texttt{Gemma-4-26B-A4B}). \texttt{mlp.gate}, dense, and \texttt{lm\_head} readouts share dual-order prefill timing versus 256-token-capped greedy judges (32 cases).}
\label{tab:app-controls}
\vspace{2pt}
\begin{tabular}{lccccc}
\toprule
\textbf{Readout (\texttt{Qwen3.6} / \texttt{Gemma-4})} & \textbf{Per-Layer Width} & \textbf{ID Acc.\ (\%)} & \textbf{OOD Acc.\ (\%)} & \textbf{Pair Latency ($B{=}1$)} & \textbf{Speedup vs.\ Judge} \\
\midrule
\texttt{Emb-4B} Avengers-Pro (Query-Only Ref.) & 2,560 & 71.28 & 68.94 & -- & -- \\
Decoded Judge + Fallback (256-tok cap) & Decoded & 79.4 / 79.5 & 76.2 / 77.2 & 10.5 / 9.6\,s & 1.0$\times$ \\
1-Tok \texttt{lm\_head} Probe & 1 & 80.2 / 79.9 & 77.8 / 77.9 & 300 / 232\,ms & 35--41$\times$ \\
Full-Dense Hidden State & 2,048 / 2,816 & 80.4 / 79.7 & 78.1 / \textbf{78.3} & 300 / 232\,ms & 35--41$\times$ \\
\rowcolor{moetintteal}
\textbf{\texttt{mlp.gate} (\textsc{MoER})} & \textbf{256 / 128} & \textbf{80.4 / 80.0} & \textbf{78.7} / 78.0 & \textbf{300 / 232\,ms} & \textbf{35--41$\times$} \\
\bottomrule
\end{tabular}
\end{table*}

\section{Backbone Model Scaling: Frozen Sparse MoEs vs.\ Dense Embeddings}
\label{app:scaling}

\begin{figure*}[t]
  \centering
  \includegraphics[width=\textwidth]{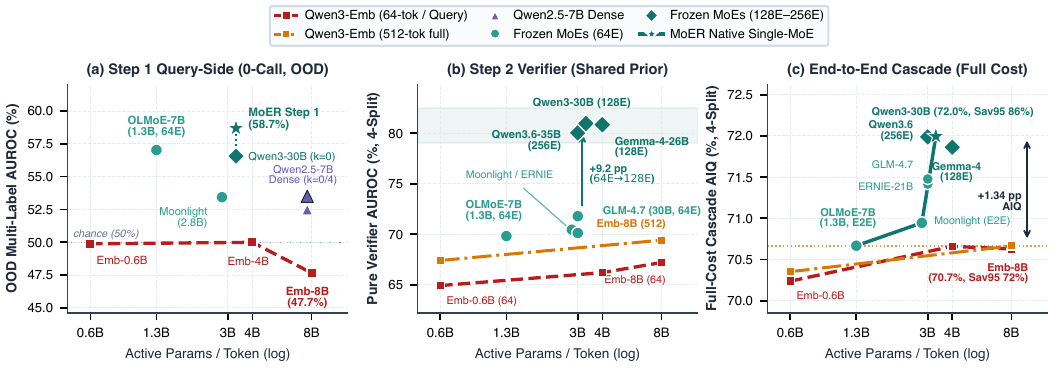}
  \caption{\textbf{Active-parameter scaling of frozen MoE backbones versus dense text embeddings (4 splits, Table~\ref{tab:app-scaling}).} \textbf{(a)}~Step~1 OOD multi-label AUROC under a shared RBF head (\texttt{Qwen3-Embedding} $0.6\text{B}\!\to\!8\text{B}$ vs.\ frozen MoEs). \textbf{(b)}~Step~2 controlled verifier AUROC (shared \texttt{Emb-4B} prior). \textbf{(c)}~Full-cost cascade AIQ ($C_{\text{ext+ver}}$) across active parameter budgets.}
  \label{fig:exp-scaling}
\end{figure*}

To evaluate whether dense text embeddings can close the routing and verification gap simply by scaling backbone capacity, we compare \texttt{Qwen3-Embedding} across more than an order of magnitude in active parameters ($0.6\text{B}\!\to\!4\text{B}\!\to\!8\text{B}$, where active equals total parameters, tested on both matched 64-token and full 512-token response spans) against seven frozen MoE backbones spanning six model families ($1.3\text{B}$--$4.0\text{B}$ active, $6.9\text{B}$--$35\text{B}$ total, $64\text{E}$--$256\text{E}$) across OpenSpec-940 and RouterBench-2K Full-6 (4 splits: 2 ID + 2 OOD; Figure~\ref{fig:exp-scaling} and Table~\ref{tab:app-scaling}).
All variants follow the identical zero-leakage folds and bill active-parameter- and span-scaled verifier costs in $C_{\text{ext+ver}}$ (FP16 vs.\ 4-bit DWQ \texttt{Qwen3-Emb-4B} shows $0.9722$ mean / $0.9732$ median cosine similarity over all 940 OpenSpec queries).
Three structural scaling contrasts emerge across all four ID and OOD settings:
\begin{itemize}[leftmargin=1.1em,itemsep=1.5pt,topsep=2pt]
\item \textbf{Dense embeddings plateau---and overfit OOD---as scale grows:} Expanding \texttt{Qwen3-Embedding} from $0.6\text{B}$ to $8\text{B}$ degrades OOD query ranking under an identical RBF head ($49.88\% \to 50.00\% \to 47.66\%$ ML-AUROC vs.\ $57.03\%$ for \texttt{OLMoE} $k{=}0$ and $58.69\%$ for \textsc{MoER} Step~1; on RouterBench-2K OOD, \texttt{DeepSeek-V2-Lite} $k{=}4$ reaches $54.88\%$ vs.\ $49.69\%$ for \texttt{Emb-8B}) and produces nearly flat full-cost cascade efficiency even on full 512-token responses.
\item \textbf{Small active MoEs overtake much larger dense encoders:} Even the smallest $1.3\text{B}$-active MoE (\texttt{OLMoE-1B-7B}) already matches or surpasses the $8\text{B}$-active embedding model in both controlled pure verification and self-contained end-to-end cascading at $6.2\times$ fewer active parameters per token.
\item \textbf{Expert granularity drives sparse scaling at fixed active compute:} Under an identical \texttt{Emb-4B} query index and prior (eliminating query-side confounding), coarse 64-expert MoEs improve steadily with total capacity and depth, whereas stepping up to fine-grained 128--256 expert routing (\texttt{Qwen3-30B-A3B}, \texttt{Gemma-4-26B-A4B}, \texttt{Qwen3.6-35B-A3B}) triggers a sharp jump in verification AUROC and OOD transfer across independent model families---including matched-capacity comparisons against 64-expert \texttt{GLM-4.7-Flash} at constant ${\sim}3\text{B}$ active parameters.
\end{itemize}

\begin{table*}[t]
\centering
\scriptsize
\setlength{\tabcolsep}{3.4pt}
\caption{\textbf{Backbone scaling audit across OpenSpec-940 and RouterBench-2K Full-6 (4-split means: 2 ID + 2 OOD; Figure~\ref{fig:exp-scaling}).} \textbf{Controlled Verifier} fixes the query index and Step~1 prior to \texttt{Emb-4B} (\textbf{ZeroC AIQ} zeroes verifier cost). \textbf{End-to-End Cascade} reports native single-backbone cascades and \textsc{MoER} Step~1 pairings.}
\label{tab:app-scaling}
\vspace{2pt}
\resizebox{\textwidth}{!}{%
\begin{tabular}{lccc ccccc ccc}
\toprule
& \multicolumn{3}{c}{\textbf{Backbone Scale}} & \multicolumn{5}{c}{\textbf{Controlled Verifier (Shared \texttt{Emb-4B} Prior)}} & \multicolumn{3}{c}{\textbf{End-to-End Cascade}} \\
\cmidrule(lr){2-4}\cmidrule(lr){5-9}\cmidrule(lr){10-12}
\textbf{Backbone / Configuration} & Act. & Tot. & $E$ & ID AUC & OOD AUC & 4-Sp AUC & AIQ & ZeroC AIQ & AIQ & S@BS & Sav95\% \\
\midrule
\multicolumn{12}{l}{\textit{Dense Text Embeddings (Active = Total Parameters; 64-tok matched \& 512-tok full response)}} \\
\texttt{Qwen3-Emb-0.6B} (64-tok) & 0.6B & 0.6B & -- & 78.72 & 51.14 & 64.92 & 70.61 & 70.67 & 70.24 & 73.15 & 65.8 \\
\texttt{Qwen3-Emb-0.6B} (512-tok) & 0.6B & 0.6B & -- & 79.45 & 55.37 & 67.41 & 70.63 & 70.67 & 70.35 & 73.06 & 65.8 \\
\texttt{Qwen3-Emb-4B} (64-tok, FP16) & 4.0B & 4.0B & -- & 78.78 & 53.64 & 66.21 & 70.66 & 70.68 & 70.66 & 73.16 & 71.7 \\
\texttt{Qwen3-Emb-8B} (64-tok) & 8.0B & 8.0B & -- & 79.89 & 54.52 & 67.21 & 70.65 & 70.73 & 70.63 & 73.43 & 71.8 \\
\texttt{Qwen3-Emb-8B} (512-tok) & 8.0B & 8.0B & -- & 80.88 & 57.97 & 69.42 & 70.78 & 70.98 & 70.66 & 73.43 & 72.1 \\
\midrule
\multicolumn{12}{l}{\textit{Frozen Sparse MoE Backbones --- Coarse 64-Expert Tier (1.3B--3.0B Active)}} \\
\texttt{OLMoE-1B-7B} (Native E2E) & 1.3B & 6.9B & 64 & 80.59 & 59.06 & 69.83 & 70.73 & 70.76 & 70.67 & 73.35 & 70.9 \\
\texttt{OLMoE-1B-7B} (+ \textsc{MoER} S1) & 1.3B & 6.9B & 64 & 80.59 & 59.06 & 69.83 & 70.73 & 70.76 & 71.19 & 73.64 & 79.9 \\
\texttt{Moonlight-16B-A3B} (Native E2E) & 2.8B & 16.0B & 64 & 82.31 & 58.59 & 70.45 & 70.73 & 70.88 & 70.95 & 72.88 & 72.2 \\
\texttt{Moonlight-16B-A3B} (+ \textsc{MoER} S1) & 2.8B & 16.0B & 64 & 82.31 & 58.59 & 70.45 & 70.73 & 70.88 & 71.14 & 73.52 & 80.2 \\
\texttt{ERNIE-4.5-21B-A3B} (+ \textsc{MoER} S1) & 3.0B & 21.0B & 64 & 82.08 & 58.18 & 70.13 & 70.96 & 71.11 & 71.41 & 74.13 & 80.1 \\
\texttt{GLM-4.7-Flash} (+ \textsc{MoER} S1) & 3.0B & 30.0B & 64 & 83.89 & 59.69 & 71.79 & 70.94 & 71.14 & 71.48 & 73.75 & 81.3 \\
\midrule
\multicolumn{12}{l}{\textit{Frozen Sparse MoE Backbones --- Fine-Grained 128--256 Expert Tier (3.0B--4.0B Active)}} \\
\texttt{Gemma-4-26B-A4B} (+ \textsc{MoER} S1) & 4.0B & 26.0B & 128 & 88.84 & \textbf{72.88} & 80.86 & 71.57 & 71.88 & 71.86 & 74.31 & 84.3 \\
\rowcolor{moetintteal}
\textbf{\texttt{Qwen3-30B-A3B} (Native E2E)} & 3.3B & 30.5B & 128 & \textbf{89.18} & 72.75 & \textbf{80.97} & 71.76 & 72.00 & \textbf{72.00} & 74.34 & \textbf{86.0} \\
\rowcolor{moetintteal}
\textbf{\texttt{Qwen3.6-35B-A3B} (+ \textsc{MoER} S1)} & 3.0B & 35.0B & 256 & 88.75 & 71.34 & 80.05 & \textbf{71.83} & \textbf{72.06} & 71.99 & \textbf{74.56} & 85.8 \\
\bottomrule
\end{tabular}%
}
\end{table*}

\section{Standalone Internal-Signal Comparison on \texttt{Qwen3-30B-A3B}}
\label{app:internals}

To test whether sparse MoE routing patterns outperform other non-embedding internal signals from the \emph{same} frozen forward pass, we extract standalone answer-token readouts from our primary Single-MoE backbone (\texttt{Qwen3-30B-A3B}, $30.5\text{B}$/$3.3\text{B}$ active, $48\text{L}\times 128\text{E}$) across OpenSpec-940 and RouterBench-2K Full-6 (4 splits: 2 ID + 2 OOD; Table~\ref{tab:app-internals}) under the identical Controlled Verifier protocol of Table~\ref{tab:app-scaling} (shared \texttt{Emb-4B} prior, folds, and verifier cost).
We compare: (i)~\texttt{lm\_head} causal likelihood (\texttt{NLL/PPL} mean, std, max, start4, end16, slope, and \texttt{Min-K\%} at $10/20/50\%$; $9\text{d}$), (ii)~\texttt{lm\_head} vocabulary entropy, top-1 prob, and top-1--top-2 margin ($9\text{d}$, and combined $18\text{d}$ \texttt{LM-Head Full}), (iii)~48-layer residual dynamics (relative update norm, layer cosine drift, start4$\to$end16 drift, log norm; $192\text{d}$), (iv)~final-layer dense states ($2{,}048\text{d}$), and (v)~\textsc{MoER} \texttt{mlp.gate} ($128$ experts/layer, $16\times$ narrower per layer than dense states):
\begin{itemize}[leftmargin=1.1em,itemsep=1.5pt,topsep=2pt]
\item \textbf{Unanimous best across all four splits and cascade metrics:} Standalone \texttt{mlp.gate} ranks first on every split (OpenSpec ID/OOD $89.80 / 67.44\%$, RouterBench ID/OOD $88.56 / 78.06\%$, 4-split mean $80.97\%$), beating $16\times$ wider last-layer dense states ($+2.70$\,pp AUROC, $+3.81$\,pp OOD, $+0.62$\,pp AIQ), residual dynamics ($+4.93$\,pp AUROC, $+7.40$\,pp OOD), and all \texttt{lm\_head} probes ($+9.99$--$12.40$\,pp).
\item \textbf{Token-level \texttt{lm\_head} signals stagnate with scale:} Under the same protocol on \texttt{OLMoE-1B-7B} ($1.3\text{B}$ active, $64\text{E}$), \texttt{lm\_head} 4-split controlled VerAUC stays nearly flat (\texttt{Full} $69.02\!\to\!70.98\%$, \texttt{NLL/Min-K\%} $67.37\!\to\!69.22\%$, \texttt{VocabEnt} $69.27\!\to\!68.57\%$), mirroring dense embedding saturation (\texttt{Emb-8B} 512-tok $69.42\%$), whereas \texttt{mlp.gate} jumps $+11.14$\,pp ($69.83\!\to\!80.97\%$) and residual dynamics $+7.82$\,pp ($68.22\!\to\!76.04\%$).
\item \textbf{Lower raw style leakage than dense and residual readouts:} On linear external-model identification (chance $18.33\%$), raw \texttt{mlp.gate} leaks less identity ($49.36\%$) than last-layer dense states ($57.69\%$) and residual dynamics ($54.36\%$), and mean centering reduces \texttt{mlp.gate} to $18.59\%$ (and dense states to $18.41\%$).
\end{itemize}

\begin{table*}[t]
\centering
\scriptsize
\setlength{\tabcolsep}{4.0pt}
\caption{\textbf{Standalone internal-signal comparison on the same frozen \texttt{Qwen3-30B-A3B} forward pass (4-split means across OpenSpec-940 and RouterBench-2K Full-6).} All signals follow the Controlled Verifier protocol of Table~\ref{tab:app-scaling}. \textbf{Width / Dim} lists per-layer or total readout dimension; \textbf{Raw ID ($\downarrow$)} is uncentered model-identity accuracy (chance $18.33\%$).}
\label{tab:app-internals}
\vspace{2pt}
\resizebox{\textwidth}{!}{%
\begin{tabular}{lc ccc cccc c}
\toprule
& & \multicolumn{3}{c}{\textbf{Pure Verification AUROC (\%)}} & \multicolumn{4}{c}{\textbf{Controlled Cascade (Shared \texttt{Emb-4B} Prior)}} & \textbf{Style Audit} \\
\cmidrule(lr){3-5}\cmidrule(lr){6-9}\cmidrule(lr){10-10}
\textbf{Standalone Internal Signal} & \textbf{Width / Dim} & ID & OOD & 4-Sp Mean & AIQ & ZeroC AIQ & S@BS & Sav95\% & Raw ID ($\downarrow$) \\
\midrule
\multicolumn{10}{l}{\textit{Same Frozen \texttt{Qwen3-30B-A3B} Forward Pass (30.5B Total / 3.3B Active, 48L $\times$ 128E; Strictly Standalone)}} \\
\texttt{LM-Head} VocabEnt + Margin & 9 & 78.60 & 58.53 & 68.57 & 70.68 & 70.77 & 73.37 & 71.7 & 25.55 \\
\texttt{LM-Head} NLL / PPL / Min-K\% & 9 & 79.47 & 58.97 & 69.22 & 70.84 & 71.00 & 73.52 & 74.3 & 34.01 \\
\texttt{LM-Head} Full (NLL + VocabEnt) & 18 & 80.18 & 61.77 & 70.98 & 70.84 & 70.89 & 73.43 & 72.7 & 35.88 \\
48L Residual Dynamics & 192 & 86.72 & 65.35 & 76.04 & 71.34 & 71.54 & 73.86 & 77.9 & 54.36 \\
Last-Layer Dense Hidden State & 2,048 & 87.61 & 68.94 & 78.27 & 71.14 & 71.36 & 73.69 & 72.6 & 57.69 \\
\rowcolor{moetintteal}
\textbf{\texttt{mlp.gate} (\textsc{MoER})} & \textbf{128 / L} & \textbf{89.18} & \textbf{72.75} & \textbf{80.97} & \textbf{71.76} & \textbf{72.00} & \textbf{74.55} & \textbf{78.9} & 49.36 \\
\midrule
\multicolumn{10}{l}{\textit{External Dense Embedding References (Controlled Verifier from Table~\ref{tab:app-scaling})}} \\
\texttt{Qwen3-Emb-4B} (64-tok, FP16) & 2,560 & 78.78 & 53.64 & 66.21 & 70.66 & 70.68 & 73.16 & 71.7 & -- \\
\texttt{Qwen3-Emb-8B} (512-tok) & 4,096 & 80.88 & 57.97 & 69.42 & 70.78 & 70.98 & 73.54 & 72.0 & -- \\
\bottomrule
\end{tabular}%
}
\end{table*}

\end{document}